%% file: bmvc_paper.tex
\documentclass{bmvc2k}
\usepackage{microtype}
\usepackage{array}
\usepackage{tabularx}
\usepackage{amsmath}
\usepackage{amssymb}
\usepackage{tablefootnote}
\usepackage{booktabs}
\usepackage{multirow}
\usepackage{longtable}
\usepackage[table]{xcolor}
\usepackage{graphicx}
\usepackage{float}
\usepackage{enumitem}
\usepackage{soul}

\title{Which Images to Add? Evaluating Image Domains for Ecological Web-Based Models}

\addauthor{Jorrit van Gils}{jorrit.van.gils@uni-jena.de}{1}
\addauthor{Aishwarya Venkataramanan}{aishwarya.venkataramanan@uni-jena.de}{1}
\addauthor{Christian Ickler}{christian.ickler@uni-jena.de}{1}
\addauthor{Joachim Denzler}{joachim.denzler@uni-jena.de}{1}

\addinstitution{
 Computer Vision Group\\
 Friedrich Schiller University Jena\\
 07743 Jena, Germany
}

\runninghead{van Gils \bmvaEtAl}{Evaluating Image Domains for Web-Based Models}

\def\eg{\emph{e.g}\bmvaOneDot}

\def\etal{\emph{et al}\bmvaOneDot}

\newcommand{\mainsession}{dom25}
\newcommand{\datasession}{dom25}

\newcommand{\ds}[1]{{\bfseries\color[HTML]{\ifcase#1\or EB6834\or EB6834\or 2A78D6\or 2A78D6\or 1BAF7A\or 1BAF7A\or 1BAF7A\or EDA100\or EDA100\or EDA100\or EDA100\fi}#1.}\,\ifcase#1\or Zahiri\or Friedrich·m\or MCC\or Jena-Moths\or Schatz\or Kutschke\or Friedrich·p\or Waarneming.nl\or Lepiforum.org\or Observation.org\or Austria-App\fi}
\newcommand{\crossdomaincond}{frozen}

\makeatletter
\renewcommand\section{\@startsection {section}{1}{\z@}{-3.5ex \@plus -1ex \@minus -.2ex}{2.3ex \@plus.2ex}{\@nobreaktrue\nobreak\normalfont\Large\bfseries\flushleft\textcolor{bmv@sectioncolor}}}
\renewcommand\subsection{\@startsection{subsection}{2}{\z@}{-3.25ex\@plus -1ex \@minus -.2ex}{1.5ex \@plus .2ex}{\@nobreaktrue\nobreak\normalfont\large\bfseries\flushleft\textcolor{bmv@sectioncolor}}}
\makeatother

\begin{document}
\raggedbottom

\maketitle

\begin{abstract}
Automated moth classification often depends on pretrained web-based models, while the value of using other image types remains unclear. We test whether curated images from underrepresented sources improve classification beyond a BioCLIP2 model fine-tuned on moth-specific GBIF data. We collect 58.7K images from eleven datasets across four domains (Museum, Camera Trap, Photographer, and Web) and compare each domain individually and mixed against size-matched GBIF controls. On held-out image sources, curated images improve shared-species accuracy by up to 5 percentage points over additional GBIF images, with the biggest gains for species with fewer than three GBIF training images. Museum and Web give the highest overall gains, while Camera Trap adds little, partly because GBIF already covers most of its species well, leaving less room for accuracy improvements. Combining three domains improves accuracy on unseen domains and increases species coverage, though it does not improve on the best single domain. For similar reasons, gains on the EU-Moths camera-trap benchmark, which is held out from training, remain within one percentage point. Overall, the value of extra ecological images depends more on images per species and the quality they add than on their domain labels. Curated data helps most when it fills gaps in existing training data.
\end{abstract}

\section{Introduction}
\label{sec:intro}
With insects accounting for over half of all known species~\cite{purvis2000}, their measured declines of over 75\% in German protected areas over 27 years~\cite{hallmann2017} highlight the global challenge of biodiversity loss~\cite{diaz2019}. Moths represent a large share of these insects~\cite{sanchez-bayo2019} and, as pollinators, natural pest controllers, and food for birds and bats~\cite{hahn2015,fox2013}, are important ecosystem service contributors~\cite{losey2006}. Furthermore, their host-plant specialisation makes them sensitive indicators of environmental change~\cite{erhardt1991}, making their dynamics a suitable metric for tracking ecosystem health~\cite{sanchez-bayo2019}. 

Automated moth monitoring builds on web-based pretraining and fine-tuning, but performance drops on non-web targets~\cite{jain2024, gardiner2025}. To determine whether adding images from underrepresented ecological domains reduces this domain gap better than additional web data, we adopt BioCLIP2~\cite{gu2025} with heterogeneously sourced GBIF moth images as our web-based \textit{prior-knowledge baseline}. We curate $\sim$59K images across four domains (Museum, Camera Trap, Photographer, and Web) to evaluate what each domain adds, independently and mixed, using frozen backbone~\cite{peugeot2023} and LoRA~\cite{hu2022} adaptations. Models are evaluated on held-out splits from every domain and on the independent EU-Moths benchmark~\cite{korsch2021}. The domain gap between web and field images, and the value of adapting pretrained models, are established~\cite{jain2024, gardiner2025, beery2018}. Less clear is what different types of curated images add to a model already pretrained on web-based biological data, and whether those gains come from the species and image sources a dataset contributes or from its domain label.

In summary, we make three contributions:
\begin{itemize}[leftmargin=1.2em, itemsep=0pt, parsep=0pt]
    \item Curate $\sim$59K moth images from eleven datasets into four domains: Museum, Camera Trap, Photographer, and Web (Section~\ref{sec:datasets}).
    \item Propose a domain evaluation framework comparing the addition of each domain, alone and mixed, against a matched budget of extra GBIF web images (Sections~\ref{sec:methods} and~\ref{sec:experimental_setup}).
    \item Demonstrate that curated domain images improve accuracy on held-out image sources by up to 5 points over extra GBIF images on shared species, while contributing up to 1 point on EU-Moths, where GBIF already covers the species well (Section~\ref{sec:results_domain}).
\end{itemize}

\section{Related Work}
\label{sec:rel_work}

\paragraph{Automated Moth Classification}
Moth monitoring has transitioned from lethal methods such as sweeping nets~\cite{freitas2021}, pheromone traps~\cite{roelofs1977} and Malaise traps~\cite{malaise1937} to non-lethal UV-light camera trapping, motivating automated image processing~\cite{zhang2023}. As in other fine-grained classification tasks~\cite{tang2025, tuia2022, vangils2022}, state-of-the-art performance relies on deep learning (DL). While early camera-trap models used ImageNet~\cite{russakovsky2015}-pretrained CNNs~\cite{krizhevsky2012} (\eg Bjerge \etal~\cite{bjerge2021}), Korsch \etal~\cite{korsch2022} showed that pretraining on iNaturalist~\cite{horn2018} improves accuracy, showing the value of task-relevant pretraining data.

\paragraph{Web-Based Data and Domain Gap}
Large-scale biodiversity platforms like GBIF~\cite{gbif_general} provide massive corpora for pretraining and fine-tuning, but models trained only on web data often suffer a domain gap when deployed to camera-trap data. Both Jain \etal~\cite{jain2024} and Gardiner \etal~\cite{gardiner2025} found that models fine-tuned on web data transfer poorly to camera-trap benchmarks. Gardiner \etal~\cite{gardiner2025} combined the web-based BioCLIP2~\cite{gu2025} backbone with GBIF fine-tuning to set the current state-of-the-art baseline on AMI, yet camera-trap performance still lags behind in-domain web accuracy. Other studies use more specialised approaches. Insect-Foundation~\cite{nguyen2024} targets insects specifically, while WildCLIP~\cite{gabeff2024} adapts CLIP to get wildlife attributes from camera-trap images. However, neither directly addresses how complementary image sources affect fine-grained moth classification. We therefore use BioCLIP2 as a biological baseline and ask whether adding curated images from underrepresented domains improves performance beyond additional GBIF data.

\paragraph{Underrepresented Domains}
While Gardiner \etal~\cite{gardiner2025} used BioCLIP2+GBIF data, these corpora mainly consist of heterogeneously sourced web images rather than for example museum images, camera-trap data or private photographer collections. Prior work addressing the shift from web pretraining to field deployment, such as Beery \etal~\cite{beery2018} for wild mammals and Gardiner \etal~\cite{gardiner2025} for moths, mainly added target-domain data during training, overlooking the potential benefits of complementary domains. Unlike Gardiner \etal~\cite{gardiner2025}, who adapt the BioCLIP2+GBIF baseline with target-domain data, we start from the same baseline and test whether four complementary domains outperform a size-matched set of extra GBIF images on held-out image sources and EU-Moths.

\section{Method}
\label{sec:methods}
\begin{figure}[H]
\begin{center}
\includegraphics[width=\linewidth]{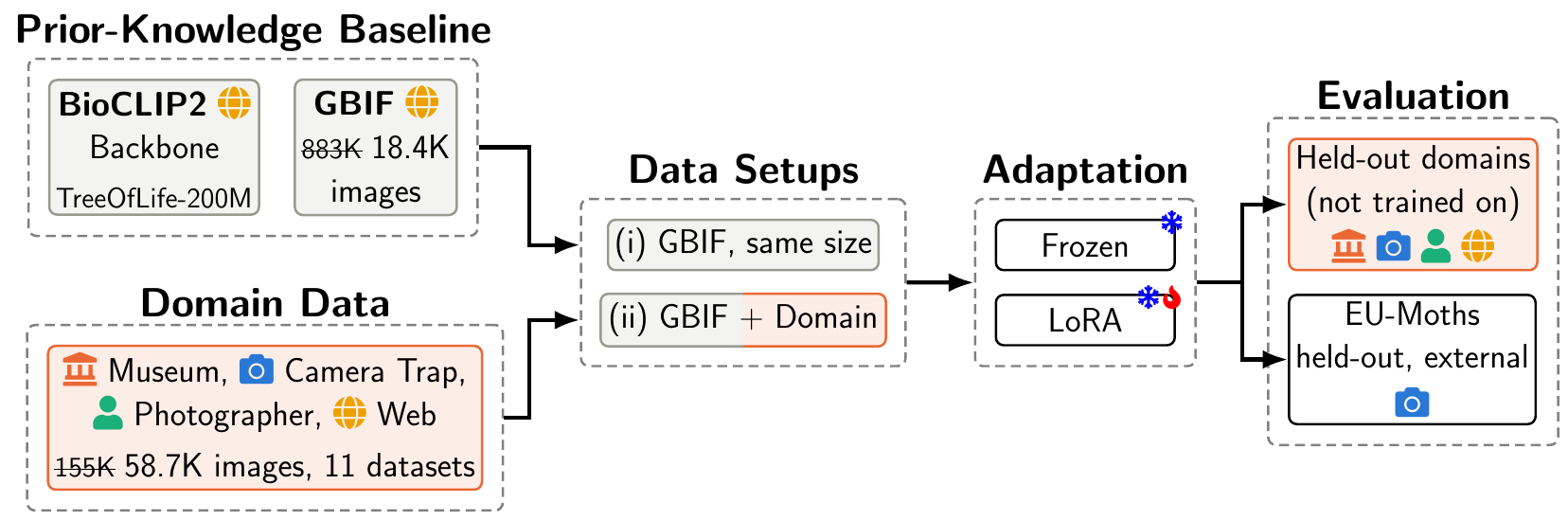}
\end{center}
\caption{\textbf{Conceptual overview of our domain evaluation.} The BioCLIP2+GBIF baseline is compared with GBIF controls (i) and models trained with additional images from curated domains (ii). Both frozen-backbone and LoRA adaptation are tested. Performance is measured on held-out images from the four domains and on EU-Moths. Numbers crossed out refer to image counts before capping.}
\label{fig:conceptual_overview}
\end{figure}

To evaluate whether curated images from underrepresented domains give larger improvements than extra GBIF data, we compare BioCLIP2+GBIF models supplemented with single or mixed domains versus size-matched GBIF controls, using frozen-backbone and LoRA adaptation (Figure~\ref{fig:conceptual_overview}).

\subsection{Prior-Knowledge Baseline: BioCLIP2 + GBIF}
\label{sec:prior_knowledge_baseline}
To replicate state-of-the-art moth classification, we pair the ecologically specialised BioCLIP2~\cite{gu2025} (ViT-L/14)~\cite{dosovitskiy2021} backbone with a moth-specific training corpus. BioCLIP2 is pretrained on TreeOfLife-200M~\cite{treeoflife_200m}, aggregating FathomNet~\cite{katija2022}, Encyclopedia of Life~\cite{parr2014}, BIOSCAN-5M~\cite{gharaee2025}, and GBIF~\cite{gbif_general}. We complement this by querying GBIF for German Lepidoptera records~\cite{gbif2026}, filtering out butterflies to yield 1.1M moth images across 2,857 species. After label standardisation and splitting (Section~\ref{par:data_standardization}), 883K training images remain, of which we use 18,360 (Section~\ref{par:domain_capping}), so the reported gains are relative to this GBIF subset rather than to the full GBIF corpus. Both corpora consist mostly of Web images (80.3\% of TreeOfLife-200M and 98\% of GBIF), with minimal Camera Trap and Photographer representation (domains defined in Section~\ref{sec:datasets}; Appendix~\ref{app:pkb_composition_overlap}).

\subsection{Collecting Curated Moth Images Across Four Domains}
\label{sec:datasets}
\begin{figure}[H]
\begin{center}
\includegraphics[width=\linewidth]{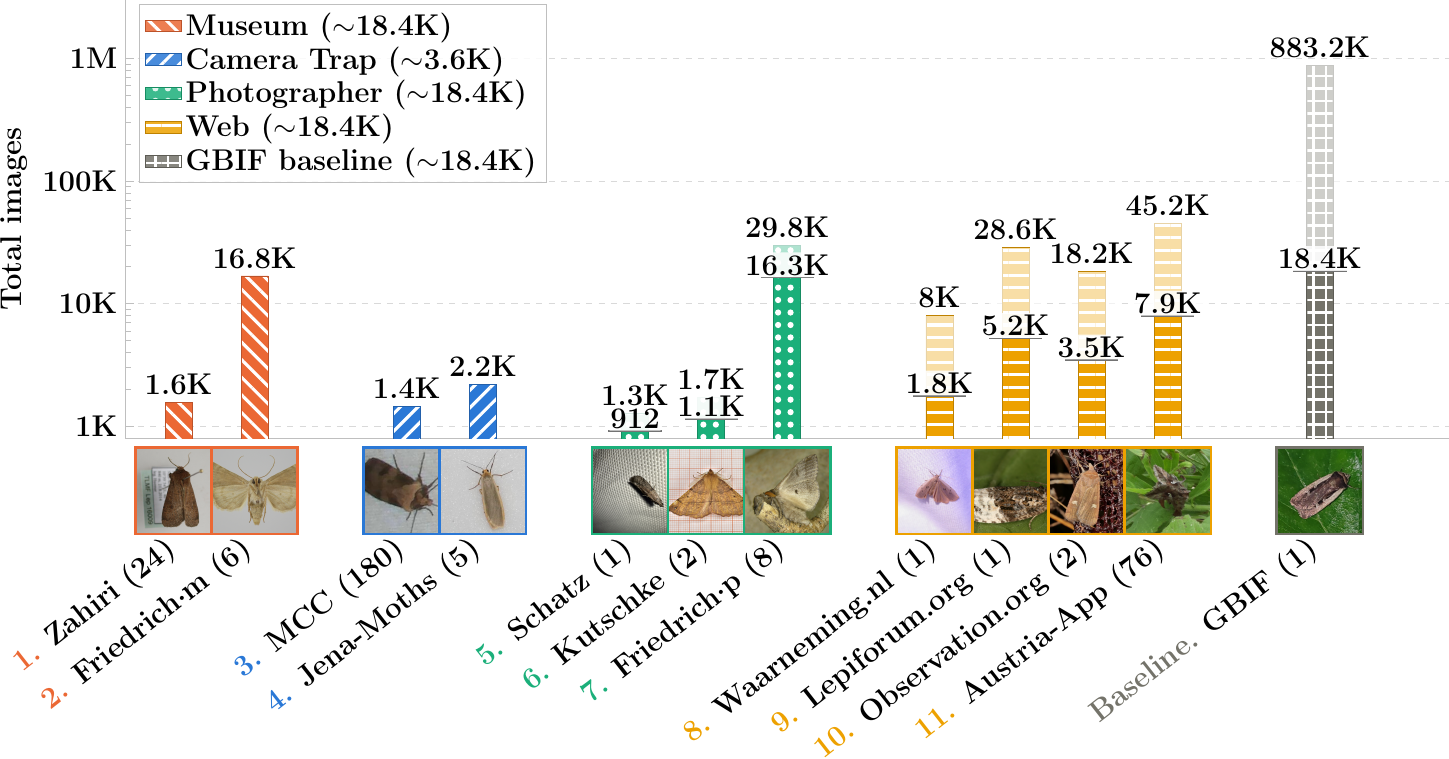}
\end{center}
\caption{Dataset sizes per domain on a log scale, with one example image per dataset, including GBIF, below its bar. Solid bars show training images after domain capping; faded bars show training images before capping. Numbers in parentheses after dataset names (1--11, plus GBIF baseline) give median images per species (Appendix~\ref{app:species_distribution_effect}). Dataset numbers, coloured by domain, are used throughout the paper.}
\label{fig:data-category_chart}
\end{figure}

We standardised and split eleven moth datasets, leaving 155K images for training (Section~\ref{sec:data_processing}). Table~\ref{tab:label_anomaly} lists the collected dataset totals. We group the sources into four domains: Museum (preserved specimens), Camera Trap (light trap images on a white screen), Photographer (high-resolution field photographs), and Web (citizen science and identification platforms). Figure~\ref{fig:data-category_chart} and Appendix~\ref{app:data_examples} provide image examples, and Appendix~\ref{app:resolution} reports their resolutions. Data were collected under applicable licenses or academic permissions, and expert taxonomists verified the labels.

To ensure a fair evaluation, domain sizes are balanced by capping each domain to our second-smallest domain Museum, reducing these to 58.7K training images (Figure~\ref{fig:data-category_chart}; Section~\ref{par:domain_capping}; Appendix~\ref{app:domain_cap_effect}). This yields three equally sized domains of 18.4K images each (Museum, Photographer, Web), while Camera Trap remains smaller at 3.6K images (uncapped).

\subsection{Data Processing}
\label{sec:data_processing}

\paragraph{Domain Volume Capping}
\label{par:domain_capping}
We cap each domain at 18,360 images and distribute them across its datasets (500-image floor, remainder proportional) and species (1-image floor, remainder proportional to their uncapped share, preserving natural frequency; Appendix~\ref{app:species_distribution_effect}). We cap the GBIF reference data at the same 18,360 images to serve as a size-matched control.

\paragraph{Data Standardisation and Deduplication}
\label{par:data_standardization}
We first bring the taxonomy labels into a species format and remove ambiguous records before splitting (Appendix~\ref{app:label_normalisation}). We remove duplicates within and amongst datasets, including GBIF, using perceptual hashing ($\tau=0$; Appendix~\ref{app:dup_threshold}), which also removes training images that overlap with the EU-Moths benchmark. We split the cleaned data 80/10/10 into training, validation, and testing via stratified sampling using \texttt{scikit-learn}~\cite{pedregosa2011}, while keeping predefined test sets (Appendix~\ref{app:splits}). Validation splits determine checkpoint selection (Section~\ref{par:training_protocol}), and test splits remain held out.

\section{Experimental Setup}
\label{sec:experimental_setup}
We describe the training (Section~\ref{sec:training}) and evaluation (Section~\ref{par:evaluation_protocol}) protocols used to evaluate each domain's contribution beyond BioCLIP2+GBIF. All models use the BioCLIP2 vision backbone~\cite{gu2025}.

\subsection{Training}
\label{sec:training}

\paragraph{Adaptation Strategies}
\label{par:adaptation_strategies}
We compare a \textit{frozen backbone}~\cite{peugeot2023}, which trains only the classification head, and \textit{Low-Rank Adaptation} (LoRA)~\cite{hu2022}, which trains low-rank weight updates on $<1\%$ of the parameters. Full fine-tuning performed the worst and required the most memory, so we moved it to Appendix~\ref{app:full_finetuning}. We use only the BioCLIP2 image encoder with a closed-set classification head, matching the linear classifiers of Gardiner \etal~\cite{gardiner2025}, so that accuracy differences reflect the added images instead of the use of text prompts.

\paragraph{Data Setups}
\label{par:data_strategies}
For every domain and dataset $X$, we compare:
(i) \textit{Size-matched GBIF:} GBIF alone trained with an increased image cap matching $X +\text{GBIF}$, so that training volumes are identical.
(ii) \textit{GBIF + $X$:} Adding domain or dataset images $X$ to GBIF. Domains include each of the four individual domains or all domains mixed under an identical cap, following the motivation to improve generalisation across domains~\cite{gulrajani2020} (Section~\ref{par:domain_capping}). Datasets evaluate each of the 11 individual sources (Appendix~\ref{app:per_run_details}). To test mixing on an unseen domain, we also train four leave-one-domain-out models, each mixing the other three domains under the same cap, with their own size-matched GBIF controls.

\paragraph{Training Protocol}
\label{par:training_protocol}
All models are optimised with AdamW and cross-entropy loss under a cosine learning-rate schedule, set to $10^{-3}$ for frozen models and $10^{-4}$ for LoRA, with no hyperparameter tuning. Based on CLIP fine-tuning studies~\cite{wortsman2022}, models train for up to 15 epochs, and we select the checkpoint with the highest EU-Moths validation accuracy (Appendix~\ref{app:convergence}). Results report mean $\pm$ standard deviation across 5 cross-validation folds, where each fold selects its own validation checkpoint (full protocol in Appendix~\ref{app:training_protocol}).

\subsection{Evaluation}
\label{par:evaluation_protocol}

\paragraph{Shared-Species Accuracy}
Models predict over all learned training classes, and we report top-1 accuracy over test images. For paired comparisons, we report \textit{shared-species accuracy} on test images from species present in both GBIF and the added source, so these subsets differ between models in size and domain composition (Appendix~\ref{app:shared_composition}). Section~\ref{sec:results_domain} additionally reports accuracy on all test images (All), where images of species a model did not learn count as errors, on test images of all GBIF species (GBIF sp.), which a model and its control share, and \textit{Coverage} (the share of target images belonging to species a model learned~\cite{saito2018}). Appendix~\ref{app:heldout_results} additionally reports accuracy on these known species (Known). To relate gains to how well GBIF already covers each species, we also split shared-species test images by the number of GBIF training images per species in the size-matched control (Appendix~\ref{app:shared_gbif}).

\paragraph{Held-Out Domains}
We cross-evaluate domain + GBIF models on the held-out test splits of the three curated domains they were not trained on (GBIF excluded). For Mixed domains, each leave-one-domain-out model is evaluated on the domain it left out, pooled over the four models. The model mixing all four domains appears only in EU-Moths and in Appendix~\ref{app:level_results}. Dataset + GBIF models are evaluated in the same way on the three domains outside their source domain.

\paragraph{EU-Moths}
We evaluate on the independent EU-Moths benchmark~\cite{korsch2021} (examples in Appendix~\ref{app:data_examples}), containing 2,205 images across 200 species (median 10 images/species). Because 7 species (3.5\%) are labelled above species level (Appendix~\ref{app:label_normalisation}), accuracy on all test images is limited to 97\% (534/552), while shared-species accuracy is unaffected. Since GBIF already covers almost all EU-Moths species, paired models have almost the same Coverage here.

\begin{figure}[!b]
\begin{center}
\IfFileExists{images/\mainsession_cross_domain_matrix_\crossdomaincond_chosen.pdf}{\includegraphics[width=0.85\linewidth]{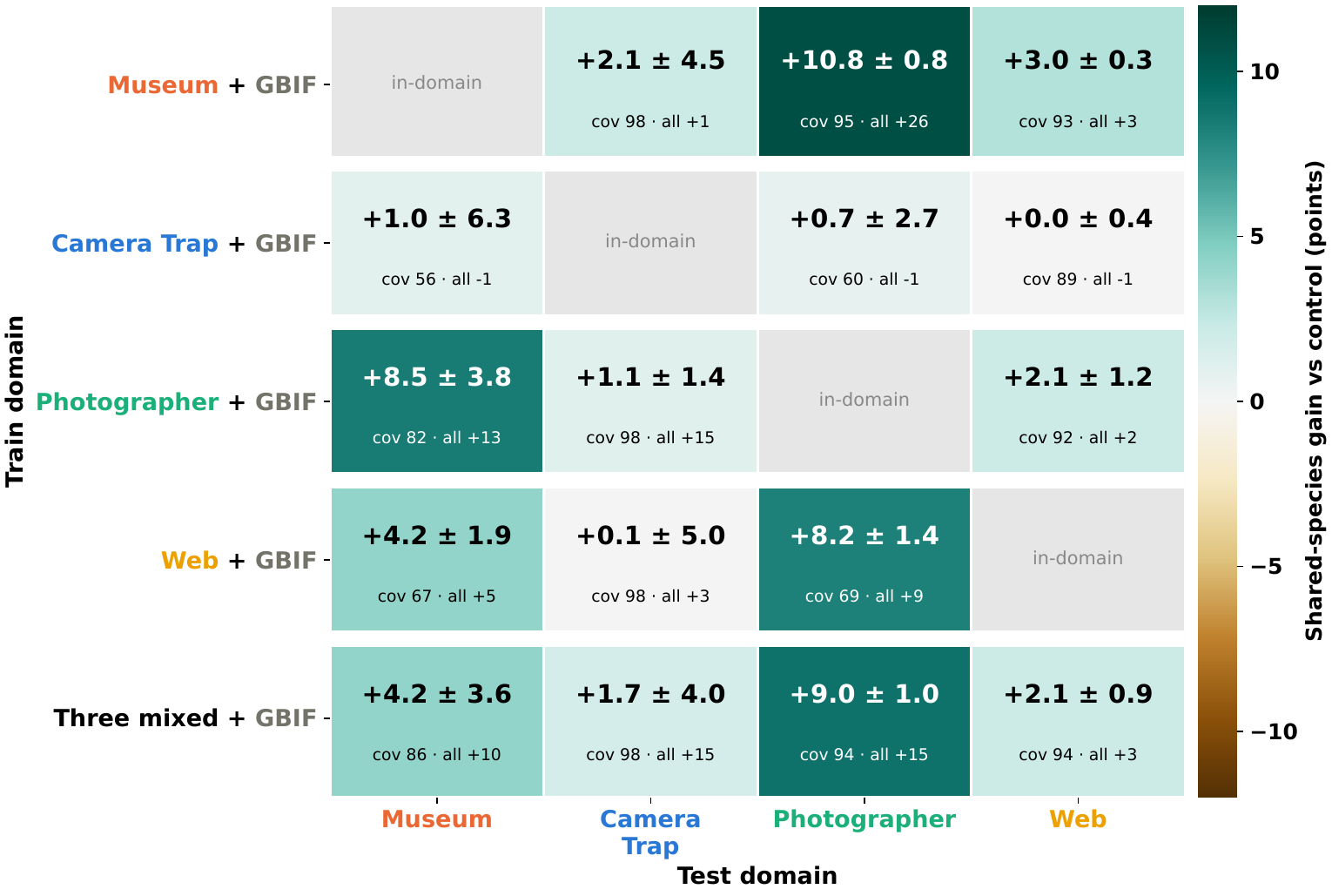}}{\fbox{\parbox{0.9\linewidth}{\centering [Matrix not available for session \mainsession]}}}
\end{center}
\caption{Shared-species gain in points (mean $\pm$ std over 5 folds) of each frozen-backbone domain + GBIF model over its size-matched GBIF control, on its shared-species subset of each held-out test domain. Three mixed + GBIF shows the leave-one-domain-out model on the domain it left out. Small numbers show Coverage (cov, \%) and accuracy difference on all test images compared to control (all, points). Grey cells are in-domain.}
\label{fig:cross_domain_matrix}
\end{figure}

\section{Results}
\label{sec:results_domain}
We first evaluate on held-out domains (Section~\ref{sec:results_heldout}) and then on EU-Moths (Section~\ref{sec:results_eu}), for both shared-species and broader classification performance. We report frozen-backbone results, as LoRA yields identical domain rankings within 1.3 points (Appendix~\ref{app:level_results}). All findings hold under the 18,360-image domain cap (Section~\ref{par:domain_capping}). Attention maps are provided in Appendix~\ref{app:attention_maps}.

\subsection{Held-Out Domains}
\label{sec:results_heldout}
\begin{table}[!b]
\centering
\caption{Point difference between each frozen-backbone domain + GBIF model and its size-matched GBIF control on (a) held-out domains and (b) EU-Moths across three test sets (Shared species, All test images, and GBIF sp.). Coverage shows test image share of species learned by control and domain + GBIF models (\%). Held-out results combine the three domains each model was not trained on. Mixed (three / all four) shows (a) the three-mixed leave-one-domain-out models on their left-out domain and (b) the model trained on all four.}
\label{tab:species_coverage}
{\footnotesize
\setlength{\tabcolsep}{3pt}
\IfFileExists{tables/\mainsession_species_coverage_rows.tex}{%
\begin{tabular}{l rrrr rrrr}
\toprule
& \multicolumn{4}{c}{\textbf{(a) Held-out domains}} & \multicolumn{4}{c}{\textbf{(b) EU-Moths}} \\
\cmidrule(lr){2-5}\cmidrule(lr){6-9}
\textbf{Domain} & \textbf{Shared} & \textbf{All} & \textbf{GBIF sp.} & \textbf{Coverage} & \textbf{Shared} & \textbf{All} & \textbf{GBIF sp.} & \textbf{Coverage} \\
\midrule
\csname @@input\endcsname tables/\mainsession_species_coverage_rows.tex
\bottomrule
\end{tabular}}{\fbox{\parbox{0.9\linewidth}{\centering[Table not available for session \mainsession]}}}
}
\end{table}
\paragraph{Shared Species} 
On held-out domains, adding domain data improves shared-species accuracy over size-matched GBIF controls, led by Museum, followed by Photographer and Web (Figure~\ref{fig:cross_domain_matrix}, Table~\ref{tab:species_coverage}\textbf{a}). Training on three domains together gives a +1.7 to +9.0 point gain on the left-out domain and matches or outperforms all individual domain models except the top performer.

These gains come from closing GBIF coverage gaps. Improvements are largest on Museum and Photographer test sets (+4.2 to +10.8 points), where GBIF controls average only 6.6--11 GBIF training images per shared species, versus 83--91 images on Web and Camera Trap test sets (+0.1 to +3.0 points, Table~\ref{tab:shared_gbif}). Rare species ($<3$ GBIF control images) gain +16.6 to +34.2 points, while more common species ($>30$ images) improve by at most 0.3 points. We also observe that gains rise with the number of species a domain shares with GBIF. Web shares $\sim$2,570 species (+5.2 points), Museum $\sim$1,440 (+5.0 points), Photographer $\sim$1,270 (+3.1 points), and Camera Trap $\sim$70 (+0.1 points). Camera Trap's low gains come from its test set being mostly Web images (82\%, Figure~\ref{fig:shared_composition}) with high GBIF representation (median 34--154 images), where control accuracy is already near the ceiling (98.6\%).

Dataset-level results show these same dynamics. The two Camera Trap datasets perform the same at the ceiling, while variation within other domains ranges from 2.7 points (Museum) to $\sim$4 points (Photographer, Web; Figure~\ref{fig:dataset_heldout_gain_chart}). Datasets with small gains (\ds{1}, \ds{5}, \ds{11}) start with strong controls (91--94\%) and share species with only 2--44\% of test images. In contrast, datasets with the largest gains (\ds{2}, \ds{7}, \ds{9}; +4.6 to +5.6 points) share more species with GBIF (995--2,535 species) and start from lower baseline controls (70--85\%).

\paragraph{Beyond Shared Species} 
Looking beyond shared species shows that Museum, Photographer, and Web increase Coverage on held-out domains by 15--19 percentage points over their GBIF controls, improving overall test gains (+6.4 to +9.8 points) beyond their shared-species scores (Table~\ref{tab:species_coverage}\textbf{a}). Even when tested only on GBIF species, Museum and Web still gain +3.6 and +4.7 points, while Camera Trap adds almost no Coverage ($\le 1.2$ point shift). The three-domain mix increases Coverage on left-out domains by 20.8 points (+8.4 points overall accuracy), with a 5.6--8.5 point drop on known species as taxonomy grows (Table~\ref{tab:cross_domain_summary}).

\subsection{EU-Moths}
\label{sec:results_eu}
EU-Moths has high GBIF coverage (median 54--64 control images per shared species, Table~\ref{tab:shared_gbif}), which raises baseline control accuracy to 96--98\%. With little room for improvement, the effects of each domain are hard to discern. Shared-species gains stay within 1 point of the control ($-1.0\pm1.0$ for Photographer to $+0.4\pm1.0$ for Museum, Table~\ref{tab:species_coverage}\textbf{b}, Figure~\ref{fig:eu_gain_chart}), and individual datasets are similarly flat apart from \ds{1} (Figure~\ref{fig:dataset_eu_gain_chart}). The four-domain combination reaches $+0.7\pm0.3$ points.

\section{Discussion}
\label{sec:discussion}

\paragraph{Accuracy Gains and Taxonomic Coverage}
We investigated whether adding curated images from underrepresented ecological domains improves fine-grained moth classification beyond the BioCLIP2+GBIF baseline~\cite{gu2025, gardiner2025}. Our findings show that curated domain images improve accuracy for shared species poorly covered by GBIF, with gains of up to 34 points for species with fewer than three training images. Gains are negligible on EU-Moths, where GBIF coverage is already high, and accuracy is near its ceiling. Curated domains also increase taxonomic coverage by adding species missing from GBIF.

\paragraph{Why Gains Differ Across Species and Datasets}
Our GBIF corpus is long-tailed, with a few common species holding most images. Under our domain cap, the median species has only one GBIF training image (Figure~\ref{fig:_species-histograms}). Curated sources spread images more evenly, and some datasets give more examples per species, such as \ds{7} with a median of eight. Museum and Web each share over 1400 species with GBIF, while Camera Trap shares only 70 species that GBIF already represents. That datasets within the same domain differ shows that domain labels alone cannot explain performance. The benefits of extra data likely depend on the species represented and the number and quality of their images, which our setup cannot separate. Frozen backbones and LoRA performed similarly, and both outperformed full fine-tuning in our experiments (Appendix~\ref{app:full_finetuning}), making them the better choice under our evaluation setup.

\paragraph{Mixing Domains and Practical Implications}
Combining three domains matched or exceeded the second-best single domain on each held-out domain, although it did not outperform the best single domain. It also increased Coverage by 20.8 percentage points on left-out domains, making it a useful strategy when the target image source is unknown. Overall, our results suggest that species composition matters more than domain labels. Datasets that add species hardly represented in GBIF tend to help most, and datasets within the same domain can differ in their benefits. Because domains also differ in resolution, background, viewpoint, and acquisition protocols, our comparisons cannot isolate the effect of the domain alone.

\paragraph{Limitations and Outlook}
\label{par:limitations}
This study has six key limitations. (1) The curated datasets are small (58.7K images) compared with the web-based corpora used in the prior-knowledge baseline. (2) Fixed domain caps and two allocation strategies limit the amount and distribution of training data (Appendix~\ref{app:allocation_comparison}). (3) We do not investigate text encoders or multimodal fine-tuning. (4) Bounding box quality is not standardised across datasets. (5) Shared-species test subsets are small for domains with limited species overlap, such as Camera Trap (11\% of held-out test images; Figure~\ref{fig:shared_composition}). (6) We do not investigate species-matched domain comparisons, larger GBIF training budgets, or stronger backbones such as BioCLIP~2.5~\cite{jianyanggu2026}, leaving these for future work.

\section{Conclusion}
\label{sec:conclusion}
We tested whether curated images from four ecological domains improve fine-grained moth classification beyond a web-based BioCLIP2+GBIF baseline, compared with adding an equal number of additional GBIF images. Curated images improved accuracy on held-out image sources by as much as 5 percentage points for shared species, with the largest gains for species minimally represented in GBIF. They also increased coverage by adding species missing from the baseline. For EU-Moths, the gains were negligible because GBIF already provides high species coverage, and accuracy is near its ceiling. Museum performed best overall, while Web performed similarly, and combining three domains improved generalisation to unseen domains without outperforming the best individual domain. Differences between datasets within the same domain also suggest that domain labels alone do not explain the benefits of additional data. Instead, the gains seem to depend on which species are represented and how many images are available per species, given the often skewed distribution of images among species. For moth classification, increasing training data should therefore focus on underrepresented species and complementary image sources, while mixing domains when the target image source is unknown. Future work should investigate these factors with larger training budgets and more comparisons of species coverage and image characteristics.

\bibliography{bmvc_references}

\clearpage

\appendix
\counterwithin{figure}{section}\counterwithin{table}{section}

\section{Prior-Knowledge Baseline Data (BioCLIP2 + GBIF)}
\label{app:pkb_composition_overlap}
\begin{figure}[H]
\begin{center}
\includegraphics[width=\linewidth]{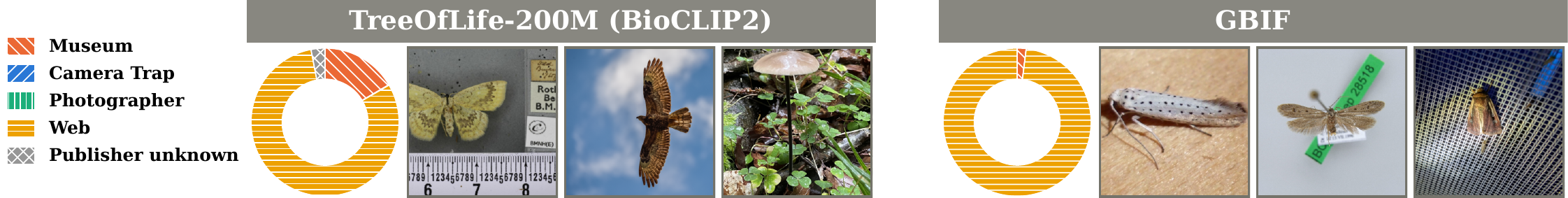}
\end{center}
\caption{Example images and domain composition of TreeOfLife-200M and GBIF.}
\label{fig:_data-pretrain_examples_pair}
\end{figure}

\begin{figure}[H]
\begin{center}
\includegraphics[width=\linewidth]{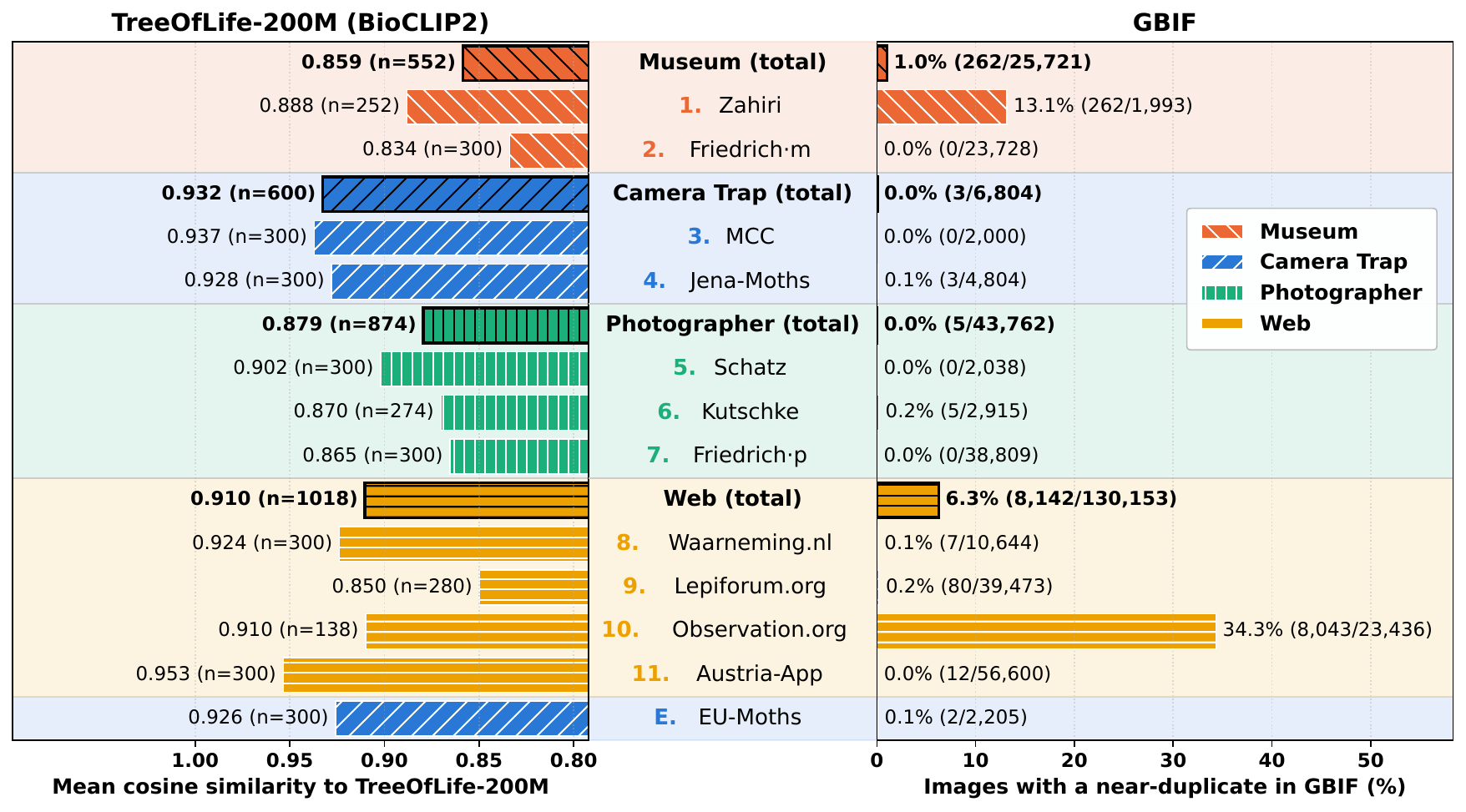}
\end{center}
\caption{Per-dataset and per-domain overlap with TreeOfLife-200M versus GBIF.}
\label{fig:_overlap-combined}
\end{figure}

Supporting Section~\ref{sec:prior_knowledge_baseline}, this appendix shows example images (Figure~\ref{fig:_data-pretrain_examples_pair}), domain composition, and overlap with our curated datasets (Figure~\ref{fig:_overlap-combined}) for the two Prior-Knowledge Baseline corpora, TreeOfLife-200M (BioCLIP2 pretraining) and GBIF.

Both baseline datasets contain moth images from pretraining and prior conditions. TreeOfLife-200M consists mostly of Web images (80.3\%), with a 16.6\% Museum component and 3.1\% unclassified. GBIF is almost completely Web with 98.0\% mostly from Observation.org with Camera Trap and Photographer sources almost absent.

The similarity analysis reveals no advantage for images from a particular domain. Based on BioCLIP2 cosine similarity, Camera Trap is most visually similar to the baseline, while Museum is least similar. Training-data with perceptual hash overlap comes from \ds10 (34.3\%) and \ds1 (13.1\%). These matches affect 6.3\% of Web images and 1.0\% of Museum images, but fewer than 0.1\% of images in either Camera Trap or Photographer.

\section{Dataset Image Examples}
\label{app:data_examples}

\begin{figure}[H]
\begin{center}
\includegraphics[width=\linewidth,height=0.86\textheight,keepaspectratio]{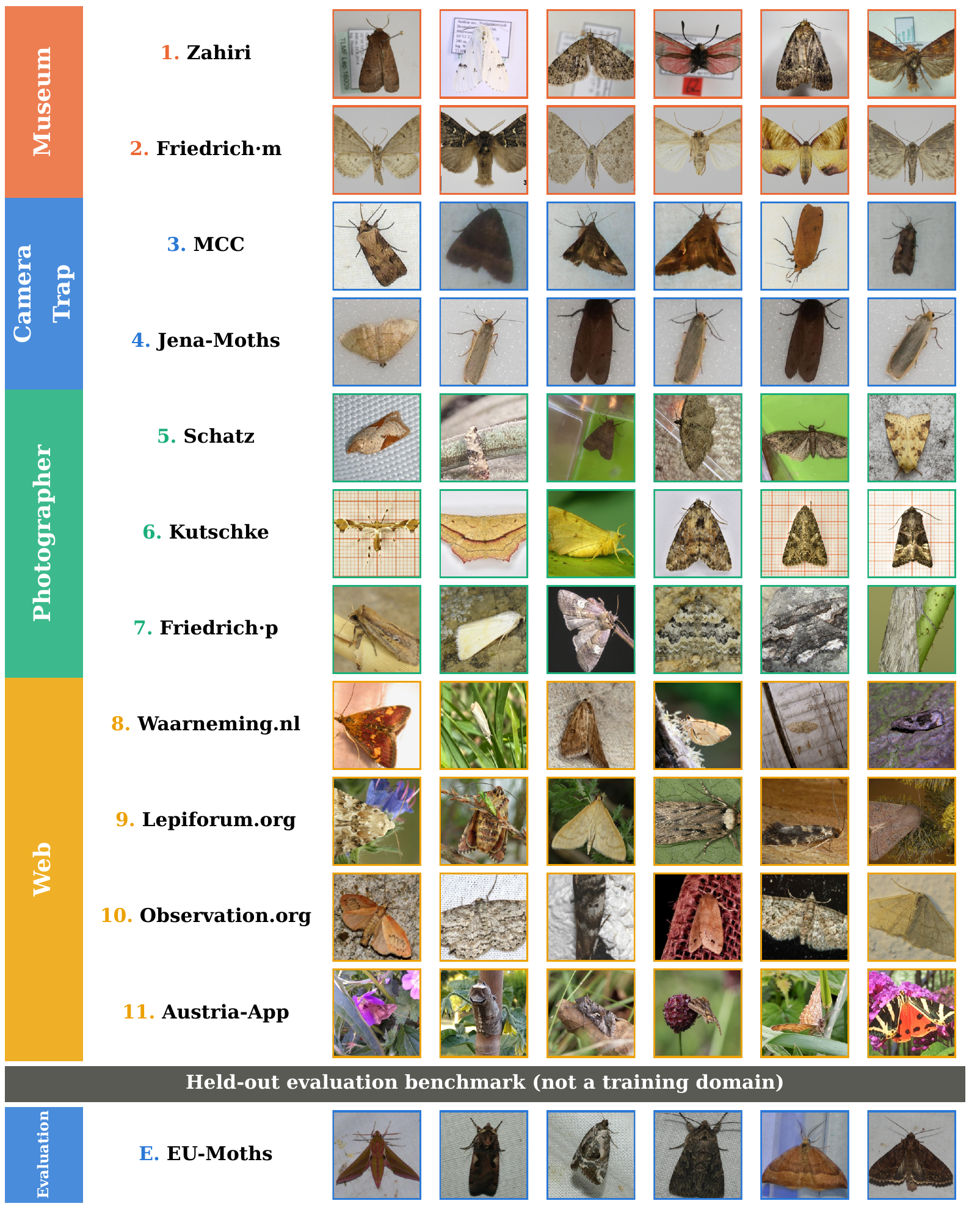}
\end{center}
\caption{Six example images per curated dataset plus EU-Moths below the banner.}
\label{fig:_domain-grid_part1}
\end{figure}

Complementing Section~\ref{sec:datasets} and Figure~\ref{fig:data-category_chart}, Figure~\ref{fig:_domain-grid_part1} shows six example images per dataset grouped by domain alongside the EU-Moths evaluation benchmark below the banner.

\section{Dataset Image Resolution}
\label{app:resolution}
Table~\ref{tab:resolution} lists median resolutions measured on 200 random images per dataset before resizing to $224\times224$ pixels for training. Median domain resolutions are 0.15 megapixels for Camera Trap single moth crops, 0.5 for Web, 2.8 for Museum, and 8.6 for Photographer, with uncropped framing varying across sources.

\begin{table}[H]
\centering
\footnotesize
\setlength{\tabcolsep}{3pt}
\begin{tabular}[t]{l r r}
\toprule
\textbf{Dataset} & \textbf{Size (px)} & \textbf{MP} \\
\midrule
\csname @@input\endcsname tables/\datasession_resolution-table_rows_a.tex
\bottomrule
\end{tabular}\hfill
\begin{tabular}[t]{l r r}
\toprule
\textbf{Dataset} & \textbf{Size (px)} & \textbf{MP} \\
\midrule
\csname @@input\endcsname tables/\datasession_resolution-table_rows_b.tex
\bottomrule
\end{tabular}
\caption{Median image resolution per dataset.}
\label{tab:resolution}
\end{table}

\section{Domain Volume Capping}
\label{app:domain_cap_analysis}
This appendix details the domain cap of Section~\ref{par:domain_capping}.

\subsection{Domain-Cap Budget Sweeps}
\label{app:domain_cap_effect}
\begin{figure}[H]
\begin{center}
\includegraphics[width=0.95\linewidth]{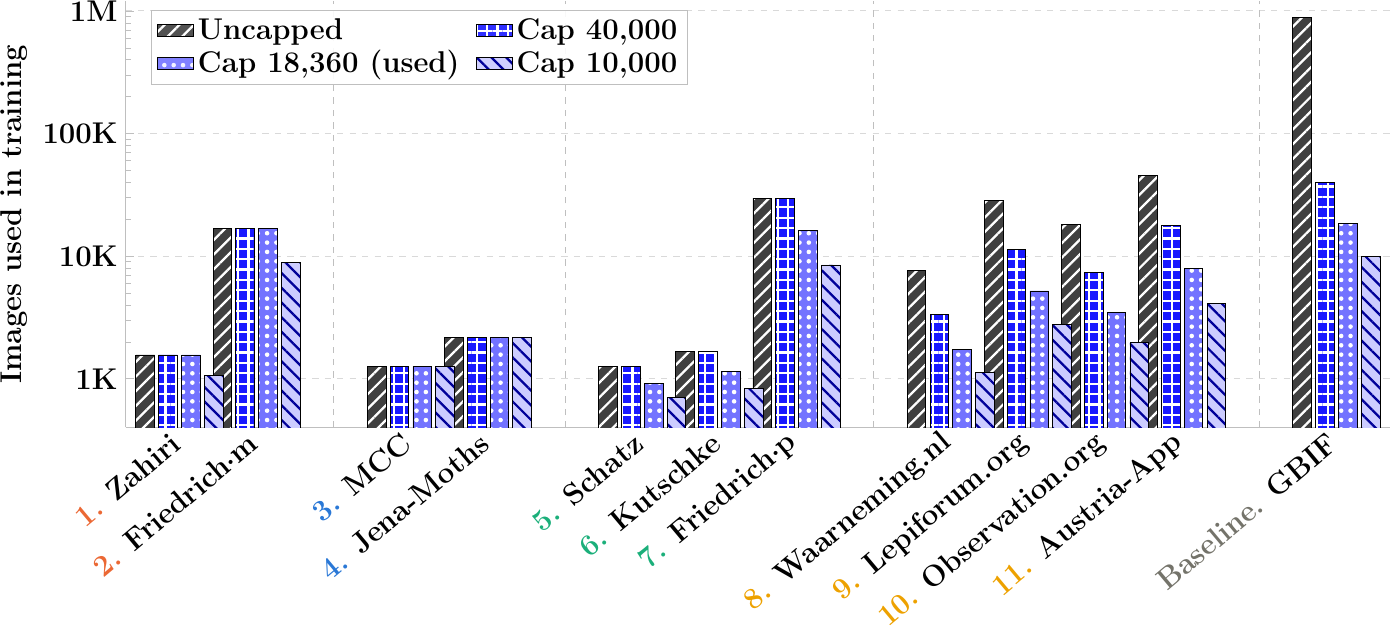}
\end{center}
\caption{Training images under candidate domain caps versus uncapped per dataset.}
\label{fig:_domain-cap-effect-chart-full}
\end{figure}

Figure~\ref{fig:_domain-cap-effect-chart-full} justifies our 18,360 domain cap by showing training image counts under candidate caps of 40,000 and 10,000 versus uncapped data. Museum and Camera Trap remain untouched at 40,000, while Photographer and Web shrink as caps tighten. The GBIF bar represents the reference set added to each domain. For the size-matched GBIF controls, extra data is added until they reach the same total size as the domain plus GBIF combined (Section~\ref{par:data_strategies}).

\subsection{Impact on Per-Species Image Distributions}
\label{app:species_distribution_effect}
\begin{figure}[H]
\begin{center}
\includegraphics[width=0.9\linewidth]{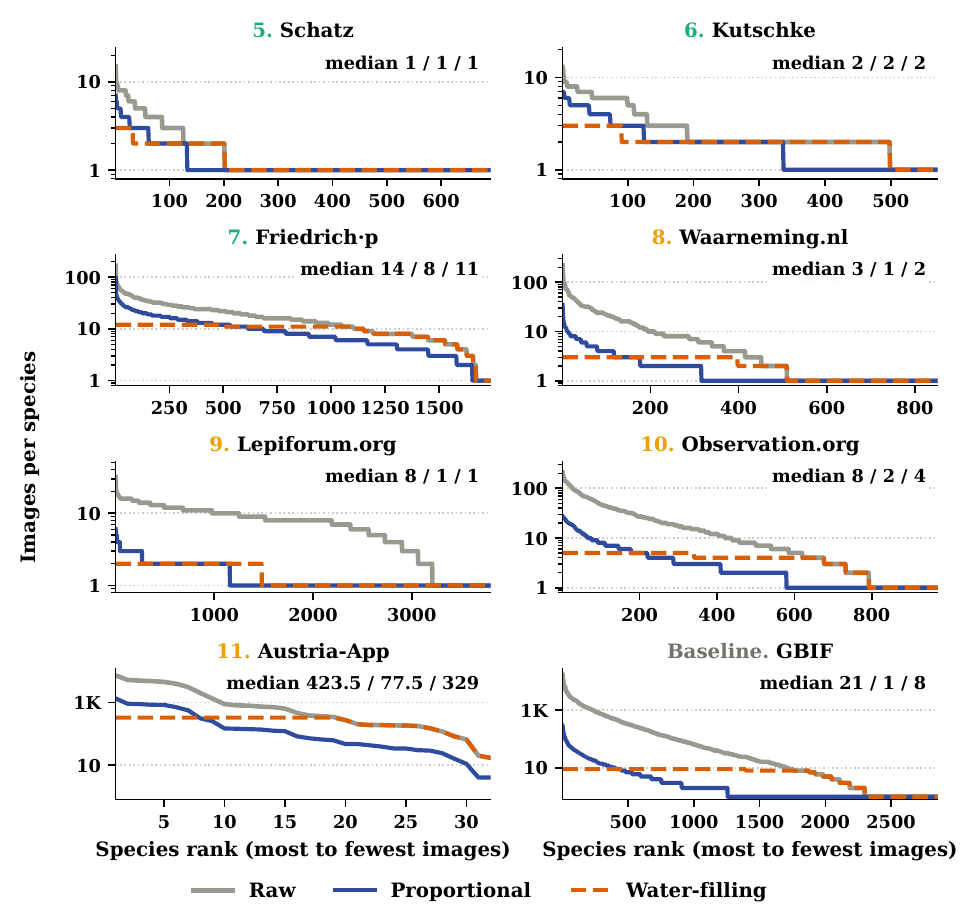}
\end{center}
\caption{Images per species for datasets reduced by the domain cap under proportional and water-filling allocations.}
\label{fig:_species-histograms}
\end{figure}

Figure~\ref{fig:_species-histograms} illustrates per-species counts for proportional allocation and water-filling. Proportional allocation preserves relative species frequencies while water-filling flattens common species down to a shared level.

\section{Preliminary Tests}
\label{app:preliminary}
All preliminary tests are evaluated on validation splits only.

\subsection{Proportional versus Water-Filling Allocation}
\label{app:allocation_comparison}
\begin{figure}[H]
\begin{center}
\includegraphics[width=\linewidth]{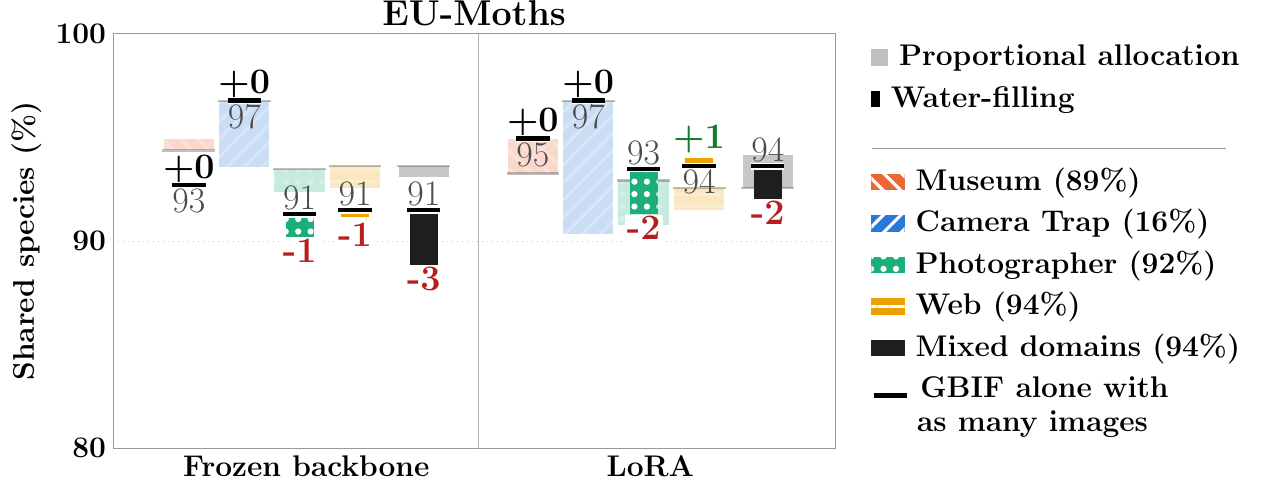}
\end{center}
\caption{EU-Moths accuracy on shared species for proportional and water-filling allocations. Given the small differences, we retain proportional allocation to preserve natural species frequencies.}
\label{fig:allocation_comparison}
\end{figure}

Supporting the allocation in Section~\ref{par:domain_capping} and limitation (2) in Section~\ref{par:limitations}, proportional allocation and water-filling yielded validation results within 2 points of each other for most domains, with larger differences for Camera Trap and Mixed domains (up to 6.5 points) as shown in Figure~\ref{fig:allocation_comparison}. We retain proportional allocation to preserve natural species frequencies.

\subsection{Full Fine-Tuning}
\label{app:full_finetuning}
\begin{figure}[H]
\begin{center}
\includegraphics[width=\linewidth]{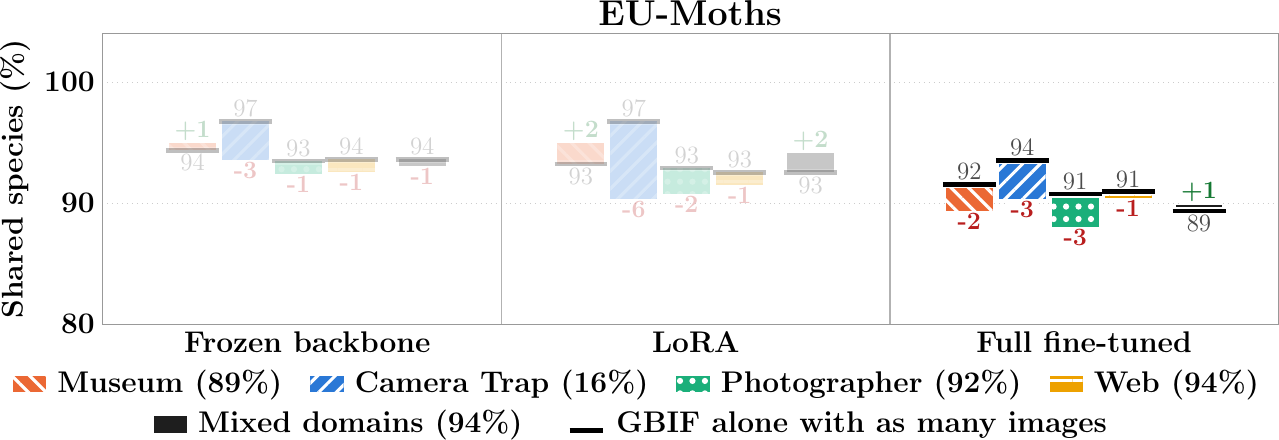}
\end{center}
\caption{EU-Moths accuracy on shared species across adaptation strategies, including full fine-tuning. Full fine-tuning underperforms.}
\label{fig:full_finetuning_category}
\end{figure}

As noted in Section~\ref{par:adaptation_strategies}, full fine-tuning underperformed compared to frozen backbones and LoRA, as shown in Figure~\ref{fig:full_finetuning_category} with its size-matched GBIF controls reaching 89--94\% on shared species versus 93--97\% for frozen backbones and LoRA, using a learning rate of $10^{-5}$. These results come from single runs without hyperparameter tuning, so they reflect our training protocol rather than a general limitation of full fine-tuning.

\section{Label Translation, Normalisation, and Ambiguity}
\label{app:label_normalisation}
This appendix details the label standardisation of Section~\ref{par:data_standardization} and the EU-Moths labels of Section~\ref{par:evaluation_protocol}. Source class names are normalised to \texttt{genus\_species}. German common names in \ds{5} and \ds{6} are mapped via taxonomic lookups. Labels not resolving to clean species pairs are classified into five anomaly categories shown in Table~\ref{tab:label_ambiguity} and Table~\ref{tab:label_anomaly}.

\begin{table}[H]
\centering
{\footnotesize
\setlength{\tabcolsep}{4pt}
\renewcommand{\arraystretch}{1.25}
\newlength{\anomlabelw}\settowidth{\anomlabelw}{\textbf{\checkmark\ chosen format}}
\newlength{\anomtextw}\setlength{\anomtextw}{\dimexpr0.49\linewidth-\anomlabelw-4\tabcolsep\relax}
\begin{minipage}[t]{0.49\linewidth}
\begin{tabular}[t]{@{}l >{\raggedright\arraybackslash}p{\anomtextw}@{}}
\toprule
\cellcolor[HTML]{3F9142}\textcolor{white}{\textbf{\checkmark\ chosen format}} &
\textit{\footnotesize genus\_species --- standard training format} \\[2pt]
\multicolumn{2}{@{}>{\raggedright\arraybackslash}p{\dimexpr\anomlabelw+\anomtextw+2\tabcolsep\relax}@{}}{\begin{itemize}[nosep,leftmargin=1em]
\item \texttt{\textcolor[HTML]{5B8DB8}{\textbf{acronicta}}\textcolor[HTML]{5A9E4D}{\textbf{\_psi}}} [EU-Moths]
\item \texttt{\textcolor[HTML]{5B8DB8}{\textbf{autographa}}\textcolor[HTML]{5A9E4D}{\textbf{\_gamma}}} [\ds{3}]
\end{itemize}} \\
\midrule
\cellcolor[HTML]{4A90C4}\textcolor{white}{\textbf{genus only}} &
\textit{\footnotesize Unspecified species-level ID} \\[2pt]
\multicolumn{2}{@{}>{\raggedright\arraybackslash}p{\dimexpr\anomlabelw+\anomtextw+2\tabcolsep\relax}@{}}{\begin{itemize}[nosep,leftmargin=1em]
\item \texttt{\textcolor[HTML]{5B8DB8}{\textbf{caradrina}}} [\ds{3}, $n$=250]
\item \texttt{\textcolor[HTML]{5B8DB8}{\textbf{tethea}}} [GBIF, $n$=14]
\end{itemize}} \\
\midrule
\cellcolor[HTML]{8B6BAE}\textcolor{white}{\textbf{subspecies}} &
\textit{\footnotesize Collapsed to genus\_species for training} \\[2pt]
\multicolumn{2}{@{}>{\raggedright\arraybackslash}p{\dimexpr\anomlabelw+\anomtextw+2\tabcolsep\relax}@{}}{\begin{itemize}[nosep,leftmargin=1em]
\item \texttt{\textcolor[HTML]{5B8DB8}{\textbf{scopula}}\textcolor[HTML]{5A9E4D}{\textbf{\_guancharia}}} [\ds{2}, $n$=28]
\end{itemize}} \\
\bottomrule
\end{tabular}
\end{minipage}\hfill
\begin{minipage}[t]{0.49\linewidth}
\begin{tabular}[t]{@{}l >{\raggedright\arraybackslash}p{\anomtextw}@{}}
\toprule
\cellcolor[HTML]{D4684B}\textcolor{white}{\textbf{species group}} &
\textit{\footnotesize Multiple morphologically indistinguishable species} \\[2pt]
\multicolumn{2}{@{}>{\raggedright\arraybackslash}p{\dimexpr\anomlabelw+\anomtextw+2\tabcolsep\relax}@{}}{\begin{itemize}[nosep,leftmargin=1em]
\item \texttt{\textcolor[HTML]{5B8DB8}{\textbf{mesapamea}}\textcolor[HTML]{5A9E4D}{\textbf{\_secalis}}\textcolor[HTML]{D4684B}{\textbf{\_-\_}}\textcolor[HTML]{5A9E4D}{\textbf{\textit{secalella}}}} [\ds{8}, $n$=176]
\end{itemize}} \\
\midrule
\cellcolor[HTML]{e34948}\textcolor{white}{\textbf{family only}} &
\textit{\footnotesize Unresolved GBIF records} \\[2pt]
\multicolumn{2}{@{}>{\raggedright\arraybackslash}p{\dimexpr\anomlabelw+\anomtextw+2\tabcolsep\relax}@{}}{\begin{itemize}[nosep,leftmargin=1em]
\item \texttt{\textcolor[HTML]{e34948}{\textbf{Adelidae}}} [GBIF, $n$=200]
\end{itemize}} \\
\midrule
\cellcolor[HTML]{E8A838}\textcolor{white}{\textbf{unusual}} &
\textit{\footnotesize Taxonomic forms / synonyms} \\[2pt]
\multicolumn{2}{@{}>{\raggedright\arraybackslash}p{\dimexpr\anomlabelw+\anomtextw+2\tabcolsep\relax}@{}}{\begin{itemize}[nosep,leftmargin=1em]
\item \texttt{\textcolor[HTML]{5B8DB8}{\textbf{mythimna}}\textcolor[HTML]{5A9E4D}{\textbf{\_sicula}}\textcolor[HTML]{999999}{\textbf{\textit{\_f\_scirpi}}}} [\ds{10}, $n$=75]
\end{itemize}} \\
\bottomrule
\end{tabular}
\end{minipage}
}
\caption{Label anomaly categories and examples.}
\label{tab:label_ambiguity}
\end{table}

To build species classes, we remove empty labels, genus-only IDs, species groups, unusual labels, and vernacular names, and we collapse subspecies to \texttt{genus\_species}. Table~\ref{tab:label_anomaly} lists anomaly frequencies per dataset.

\begin{table}[H]
\centering
{\small
\setlength{\tabcolsep}{5pt}
\renewcommand{\arraystretch}{1.25}
\resizebox{\linewidth}{!}{%
\begin{tabular}{l *{5}{c} r}
\toprule
\textbf{Dataset} &
\cellcolor[HTML]{4A90C4}\textcolor{white}{\textbf{genus only}} &
\cellcolor[HTML]{8B6BAE}\textcolor{white}{\textbf{subsp.}} &
\cellcolor[HTML]{D4684B}\textcolor{white}{\textbf{species groups}} &
\cellcolor[HTML]{e34948}\textcolor{white}{\textbf{family only}} &
\cellcolor[HTML]{E8A838}\textcolor{white}{\textbf{unusual}} &
\textbf{Total} \\
\midrule
\csname @@input\endcsname tables/\datasession_anomaly-table_rows.tex
\bottomrule
\end{tabular}
}}
\caption{Label anomaly frequencies per dataset. Total gives all collected moth images per dataset before label standardisation and splitting.}
\label{tab:label_anomaly}
\end{table}

\section{Duplicate Removal}
\label{app:dup_threshold}
\begin{figure}[H]
\begin{center}
\IfFileExists{images/_data_dedup.jpg}{\includegraphics[width=\linewidth]{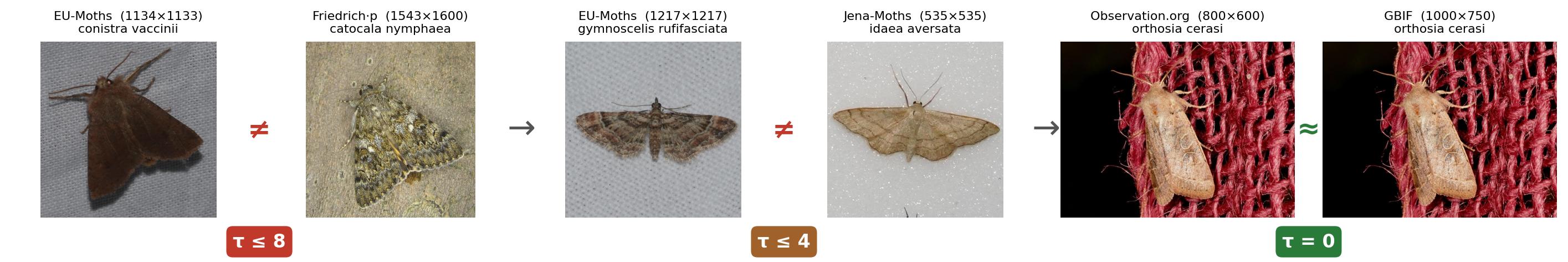}}{\fbox{\parbox{0.9\linewidth}{\centering[Figure images/\_data\_dedup.jpg not copied yet]}}}
\end{center}
\caption{Image pairs detected with pHash at decreasing thresholds. Relaxing the threshold introduces matches between images that have nothing in common, yet the strictest setting  ($\tau = 0$) detects duplicates across datasets even when resolutions differ.}
\label{fig:_data_hamming}
\end{figure}

Following Section~\ref{par:data_standardization}, near-duplicates across all datasets, including GBIF, are removed prior to splitting using 64-bit perceptual hashing with Hamming distance threshold $\tau = 0$ as shown in Equation~\ref{eq:dedup}.
\begin{equation}
\text{duplicate}(i,j) = \mathbb{1}\big[d_H(h_i, h_j) \le \tau\big].
\label{eq:dedup}
\end{equation}
This removes 38782 of 2.03 million images affecting between 0.1\% and 7.4\% of each curated dataset, as well as cross-dataset GBIF overlaps, while keeping EU-Moths complete. Figure~\ref{fig:_data_hamming} shows example pairs.

\section{Dataset Splits}
\label{app:splits}
\begin{figure}[H]
\begin{center}
\includegraphics[width=\linewidth]{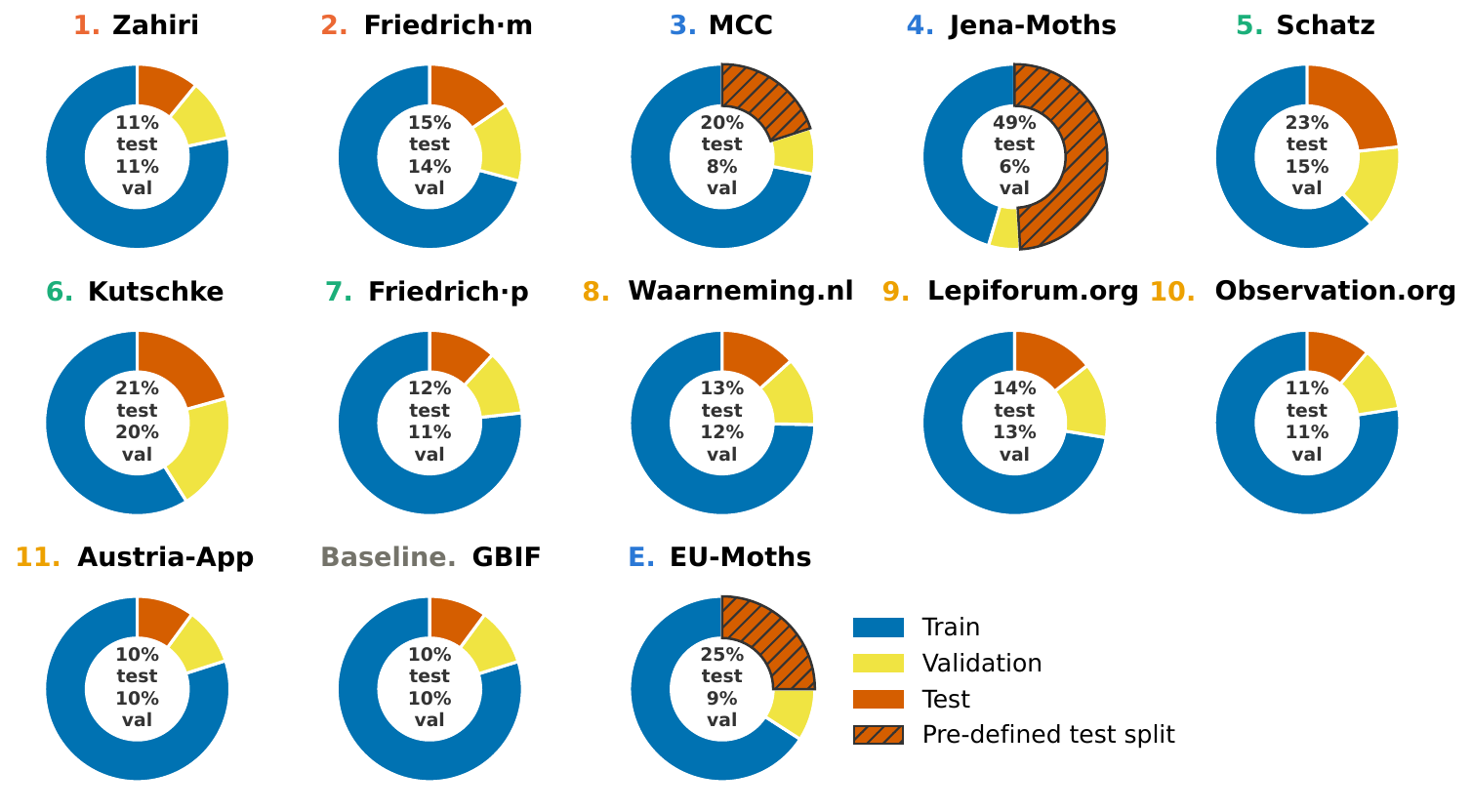}
\end{center}
\caption{Train validation and test split proportions per dataset grouped and numbered by domain.}
\label{fig:_splits_chart_new}
\end{figure}

Following Section~\ref{par:data_standardization}, we split our datasets into train, validation and test sets per species using an 80/10/10 ratio where possible (Figure~\ref{fig:_splits_chart_new}) while preserving fixed test partitions for EU-Moths, \ds{3} and \ds{4}. For cross-validation, the training and validation pool is divided into 5 folds per species with a fixed random seed of 42.

\section{Full Training Protocol}
\label{app:training_protocol}
This appendix extends Section~\ref{par:training_protocol}, with all settings in Table~\ref{tab:training_hyperparameters}. BioCLIP2 is trained from its TreeOfLife-200M initialisation using either a frozen backbone with a linear head or LoRA adaptation applied to every transformer block MLP projection. Full end-to-end fine-tuning served as a preliminary baseline.

\begin{table}[H]
\centering
\caption{Hyperparameters and operational training settings for BioCLIP2 experiments.}
\label{tab:training_hyperparameters}
{\footnotesize
\begin{tabularx}{\linewidth}{l l >{\raggedright\arraybackslash}X}
\toprule
\textbf{Category} & \textbf{Parameter / Setting} & \textbf{Value} \\
\midrule
\multirow[t]{2}{*}{\textbf{Preprocessing}} & Image size and crop & $224\times224$ bicubic resize and centre crop \\
 & Normalisation & CLIP standard constants \\
\midrule
\textbf{Augmentation} & Spatial and colour & RandomResizedCrop, horizontal flip, medium colour jitter \\
\midrule
\multirow[t]{6}{*}{\textbf{Optimisation}} & Optimiser & AdamW with weight decay $1\times10^{-4}$ \\
 & Loss function & Cross-entropy \\
 & Learning rate schedule & Cosine annealing with $T_{\text{max}} = 15$ epochs \\
 & Learning rate & $1\times10^{-3}$ Frozen / $1\times10^{-5}$ Fine-tuned / $1\times10^{-4}$ LoRA \\
 & LoRA rank / alpha & 8 / 16 \\
 & Epochs & Up to 15 selecting the checkpoint with highest EU-Moths validation accuracy \\
\midrule
\multirow[t]{3}{*}{\textbf{Effective Batch Size}} & Frozen strategy & 64 \\
 & LoRA strategy & 24 \\
 & Fine-tuned strategy & 24 \\
\bottomrule
\end{tabularx}
}
\end{table}

We combine multiple datasets by aligning their classes and merging the source records. No extra deduplication is needed here because duplicates were already removed before splitting. Training runs in PyTorch 2.6, starting from the OpenCLIP Hugging Face checkpoint, submitted as SLURM array jobs on NVIDIA RTX 3090 GPUs.

\section{Training Convergence}
\label{app:convergence}
\begin{figure}[t]
\begin{center}
\IfFileExists{images/\mainsession_convergence.pdf}{\includegraphics[width=\linewidth]{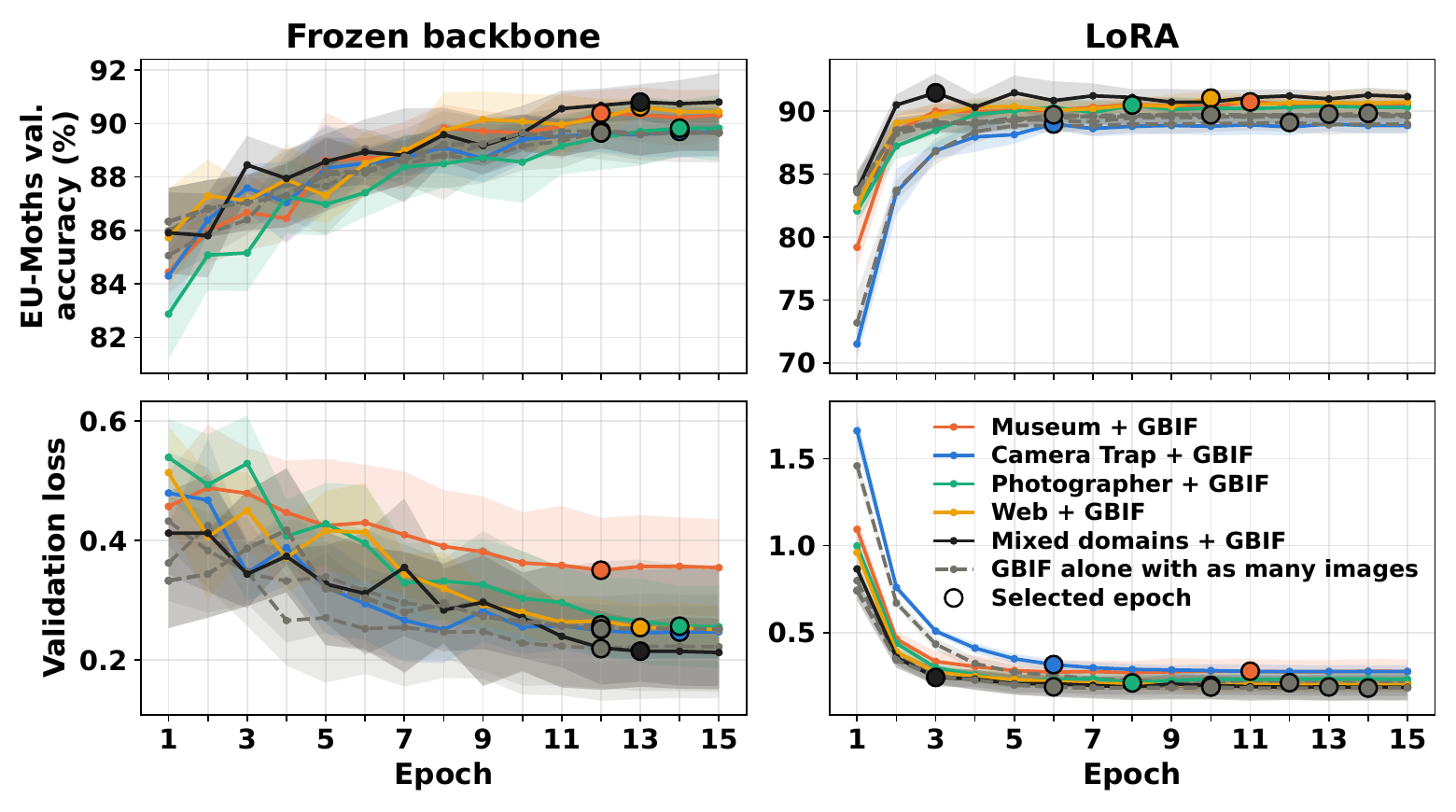}}{\fbox{\parbox{0.9\linewidth}{\centering[Convergence figure not available for session \mainsession]}}}
\end{center}
\caption{EU-Moths validation accuracy and loss per epoch for domain models and controls.}
\label{fig:convergence}
\end{figure}

Supporting the checkpoint selection in Section~\ref{par:training_protocol}, Figure~\ref{fig:convergence} shows validation accuracy and loss per epoch. LoRA gains 7.1 points on average by the second epoch and 2.3 points subsequently, while the frozen backbone improves more gradually by 3.6 points from the second epoch to the end. Selected checkpoints lie between epochs 3 and 13 for LoRA and 5 and 15 for the frozen backbone, on average 0.4 and 0.3 validation points above the final epoch.

\section{Training Runs}
\label{app:per_run_details}
Complementing Sections~\ref{par:data_strategies} and~\ref{par:evaluation_protocol}, Tables~\ref{tab:domain_training_runs} and~\ref{tab:dataset_training_runs} list every training set used with training species counts and test accuracies. Across all runs, LoRA and frozen models average 91\% top-1 accuracy on EU-Moths.

{\footnotesize
\setlength{\tabcolsep}{2pt}
\renewcommand{\arraystretch}{1.05}
\begin{longtable}{ l >{\raggedright\arraybackslash}p{3.3cm} *{5}{r} }
\caption{Domain-level training runs with training species count and EU-Moths test accuracy.}
\label{tab:domain_training_runs}\\
\toprule
\textbf{Domain} & \textbf{Training data} & \textbf{Training sp.} & \textbf{Frozen} & \textbf{LoRA} & \textbf{Ctrl.\ Frozen} & \textbf{Ctrl.\ LoRA} \\
\midrule
\endfirsthead
\toprule
\textbf{Domain} & \textbf{Training data} & \textbf{Training sp.} & \textbf{Frozen} & \textbf{LoRA} & \textbf{Ctrl.\ Frozen} & \textbf{Ctrl.\ LoRA} \\
\midrule
\endhead
\bottomrule
\endfoot
\input{tables/\mainsession_head_composition_rows}
\end{longtable}
}

{\footnotesize
\setlength{\tabcolsep}{2pt}
\renewcommand{\arraystretch}{1.05}
\begin{longtable}{ l >{\raggedright\arraybackslash}p{3.3cm} *{5}{r} }
\caption{Dataset-level training runs with training species count and EU-Moths test accuracy.}
\label{tab:dataset_training_runs}\\
\toprule
\textbf{Domain} & \textbf{Training data} & \textbf{Training sp.} & \textbf{Frozen} & \textbf{LoRA} & \textbf{Ctrl.\ Frozen} & \textbf{Ctrl.\ LoRA} \\
\midrule
\endfirsthead
\toprule
\textbf{Domain} & \textbf{Training data} & \textbf{Training sp.} & \textbf{Frozen} & \textbf{LoRA} & \textbf{Ctrl.\ Frozen} & \textbf{Ctrl.\ LoRA} \\
\midrule
\endhead
\bottomrule
\endfoot
\input{tables/\mainsession_ablations_head_composition_rows}
\end{longtable}
}

\section{Attention Maps}
\label{app:attention_maps}
\begin{figure}[H]
\begin{center}
\includegraphics[width=\linewidth]{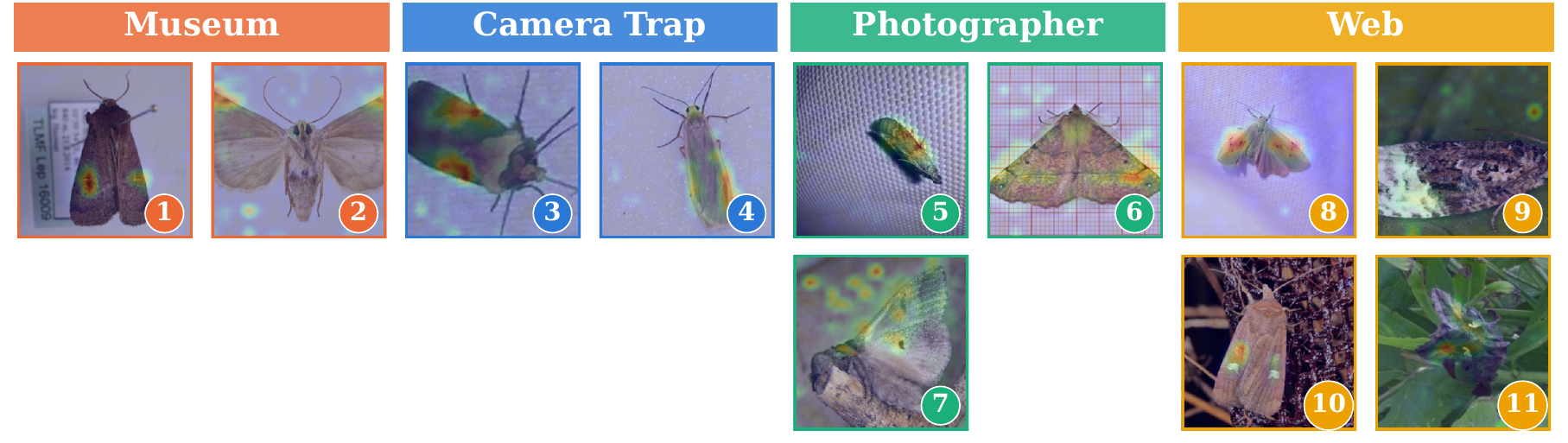}\\[4pt]
{\small (a) GBIF alone}\\[8pt]
\includegraphics[width=\linewidth]{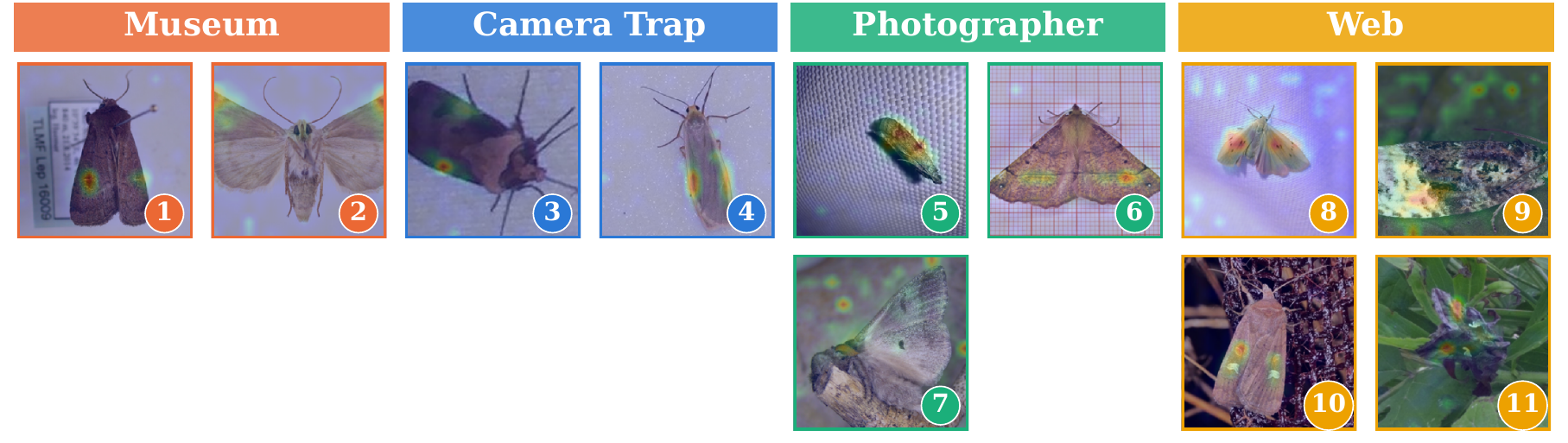}\\[4pt]
{\small (b) GBIF + all domains mixed}
\end{center}
\caption{Gradient-weighted attention rollout for test images using LoRA models trained on GBIF alone and GBIF mixed with all domains. Numbers refer to datasets in Figure~\ref{fig:data-category_chart}.}
\label{fig:attention_maps}
\end{figure}

Figure~\ref{fig:attention_maps} uses the dataset thumbnails of Figure~\ref{fig:data-category_chart}, numbered as there. Attention maps computed with gradient-weighted attention rollout show that focus falls mainly on identifying wing patterns, with minor background spots. Combining all domains shifts focus in select images, such as from the grid background to the wing bands in Photographer image 6 and away from background spots in Photographer image 7, while leaving most unchanged.

\section{Shared-Species Test Subsets}
\label{app:shared_composition}
\begin{figure}[!b]
\begin{center}
\textbf{(a)} Held-out domains\\
\includegraphics[width=\linewidth]{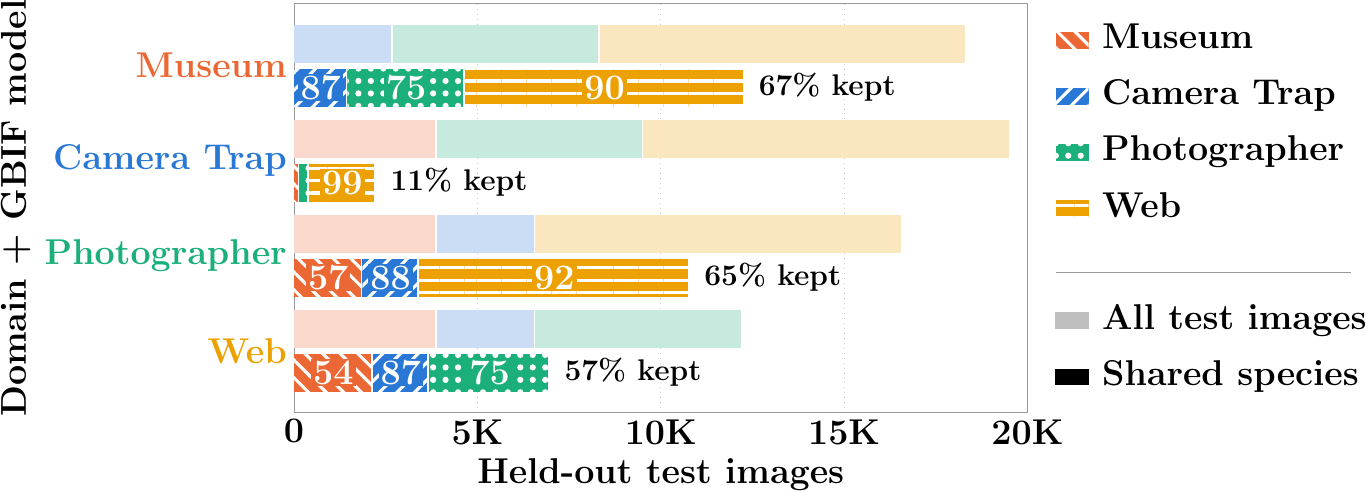}\\[6pt]
\textbf{(b)} EU-Moths\\
\includegraphics[width=\linewidth]{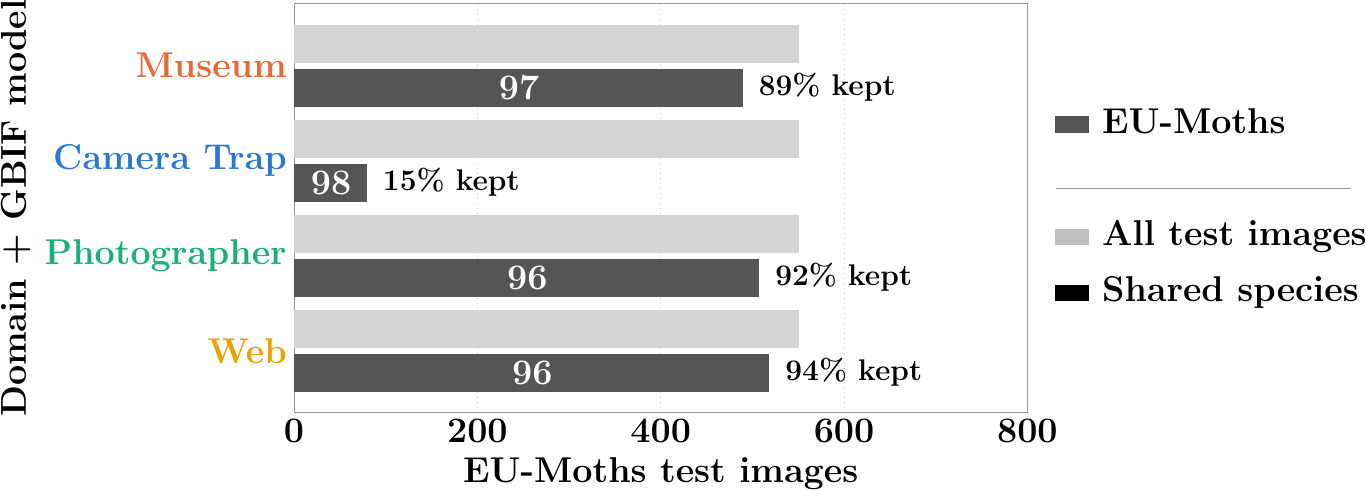}
\end{center}
\caption{Test images per domain + GBIF model on (a) held-out domains and (b) EU-Moths (faded) and the shared-species images kept for the comparison with the size-matched GBIF control (solid), coloured by test domain. Numbers in the bars give the control's accuracy (\%) and labels the share of test images kept.}
\label{fig:shared_composition}
\end{figure}

This appendix details the shared-species test subsets of Sections~\ref{par:evaluation_protocol} and~\ref{sec:results_domain}. Figure~\ref{fig:shared_composition}\textbf{a} shows, per domain + GBIF model, all held-out test images and the images of shared species that remain for the paired comparison. Museum, Photographer, and Web keep 57\%--67\% of their held-out test images, spread over all three target domains. Camera Trap keeps 11\% (2,234 images).

\subsection{Test Composition}
\label{app:shared_test_composition}

For Museum, Photographer, and Web, the kept images largely keep the domain composition of all test images, with each test domain's share changing by at most 8 points. For Camera Trap, which shares only 73 species with GBIF, the share of Web images rises from 51\% of all test images to 82\% of the kept images, and the control already classifies 98.6\% of these Web images correctly. This leaves little room for a gain on Camera Trap's shared species. Restricting the comparison to shared species scores each model and its control on the same species, but the remaining test images can differ between models in domain composition and in how hard they already are for the control.

On EU-Moths (Figure~\ref{fig:shared_composition}\textbf{b}), Museum, Photographer, and Web keep 89\%--94\% of the 552 test images, covering 178--188 of the 200 species. Camera Trap keeps 15\% (81 images, 31 species). Controls classify 96\%--98\% of the kept images correctly.

\subsection{GBIF Images per Species}
\label{app:shared_gbif}
Table~\ref{tab:shared_gbif} describes the shared-species test images by the GBIF training images per species of the size-matched control, averaged over folds. Since the domain cap samples GBIF proportionally, these counts follow how many images GBIF holds per species. On Museum and Photographer test images, the shared species of Museum, Photographer, and Web have a median of 6.6--11 GBIF training images, against 54--91 on Web and Camera Trap test images and on EU-Moths. Camera Trap's shared species have a median of 34--154 on every test set. Over the 12 held-out comparisons, control accuracy (Figure~\ref{fig:shared_composition}) rises with this median (Spearman $\rho=0.87$) and the gain falls ($\rho=-0.76$). Species with fewer than 3 GBIF training images gain +16.6 to +34.2 points in all 12 comparisons, while species with more than 30 gain between $-2.7$ and +0.3 points, also on Museum test images where the control reaches only 79\%--85\% on them. EU-Moths follows the same pattern.

\begin{table}[H]
\centering
\caption{Shared-species test images per frozen-backbone domain + GBIF model and test set. Med.\ gives the median GBIF training images per species in the size-matched control (mean over folds). Split by these counts, n gives test images per fold, Ctl.\ the control's accuracy (\%), and Gain the model's difference to the control (points).}
\label{tab:shared_gbif}
{\footnotesize
\setlength{\tabcolsep}{2pt}
\begin{tabular}{ll r rrr rrr rrr}
\toprule
& & & \multicolumn{3}{c}{\textbf{$<$3}} & \multicolumn{3}{c}{\textbf{3--30}} & \multicolumn{3}{c}{\textbf{$>$30}} \\
\cmidrule(lr){4-6}\cmidrule(lr){7-9}\cmidrule(lr){10-12}
\textbf{Domain} & \textbf{Test domain} & \textbf{Med.} & n & Ctl. & Gain & n & Ctl. & Gain & n & Ctl. & Gain \\
\midrule
\csname @@input\endcsname tables/\mainsession_shared_gbif_rows.tex
\bottomrule
\end{tabular}
}
\end{table}

\section{Held-Out Domain and EU-Moths Results}
\label{app:level_results}
This appendix extends Section~\ref{sec:results_domain} on held-out domains (Appendix~\ref{app:heldout_results}) and EU-Moths (Appendix~\ref{app:eu_results}), each first at the domain level and then at the dataset level. Dataset numbers follow Figure~\ref{fig:data-category_chart}.

\subsection{Held-Out Domains}
\label{app:heldout_results}

\begin{figure}[H]
\begin{center}
\IfFileExists{images/\mainsession_heldout_gain_chart_shared.pdf}{\includegraphics[width=\linewidth]{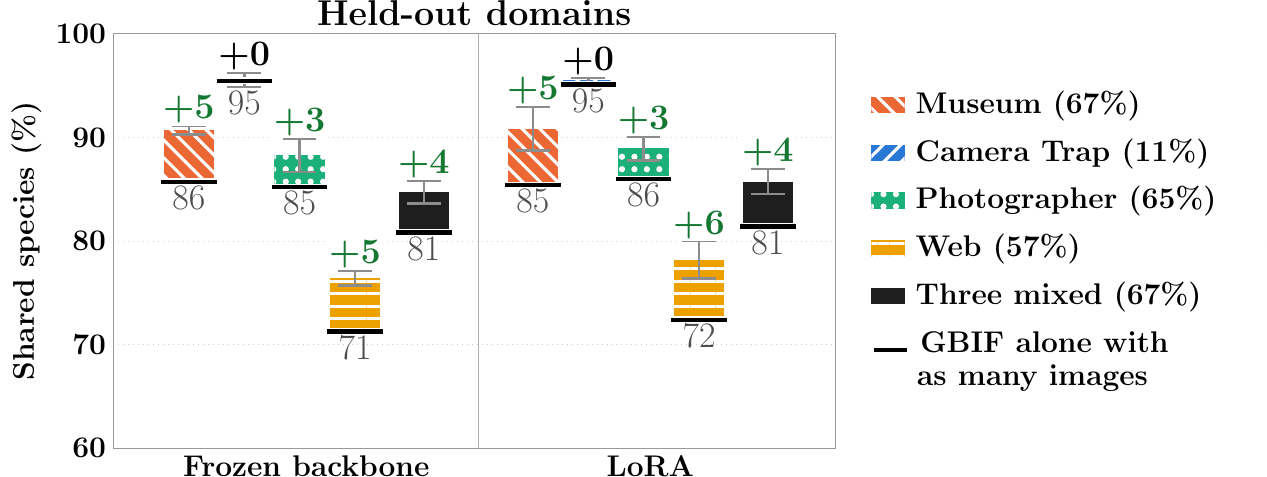}}{\fbox{\parbox{0.9\linewidth}{\centering[Held-out figure not available for session \mainsession]}}}
\end{center}
\caption{Shared-species accuracy of each domain + GBIF model vs.\ size-matched GBIF control on pooled held-out curated domains (for Mixed domains, the domain each leave-one-domain-out model left out). Bars start at control performance (solid lines) and show point differences. Legend percentages give the share of test images from shared species. Each domain is evaluated on its own shared-species subset, so absolute levels are not comparable across domains and each bar compares only to its own control.}
\label{fig:heldout_gain_chart}
\end{figure}

\paragraph{Domain Level}
Figure~\ref{fig:heldout_gain_chart} pools the gains of Figure~\ref{fig:cross_domain_matrix} per model and shows the control accuracy each gain starts from. With the frozen backbone, Museum and Web gain $+5.0\pm0.4$ and $+5.2\pm0.7$ points over their controls, and Photographer $+3.1\pm1.6$, with LoRA gains within 0.6 points of these. Web's pooled gain matches Museum's because its held-out set contains no Web images. Three mixed domains gain $+3.9\pm1.1$ points (frozen) and $+4.3\pm1.2$ (LoRA) on the domain they left out.

Table~\ref{tab:cross_domain_summary} gives accuracy on all test images (All), on known species (Known), and Coverage, pooled over the held-out domains of each model. Mixed domains + GBIF reaches 80.7\% on all four domains, and three mixed domains reach 64.5\% on the domain they left out, 16.2 points below.

\begin{table}[H]
\centering
\caption{Held-out domain accuracy of frozen backbone domain plus GBIF models on all test images (All), known species (Known), and Coverage (\%).}
\label{tab:cross_domain_summary}
{\footnotesize
\setlength{\tabcolsep}{2pt}
\IfFileExists{tables/\mainsession_cross_domain_summary_rows.tex}{%
\begin{tabularx}{\linewidth}{l l l r r X}
\toprule
\textbf{Domain} & \textbf{Training data} & \textbf{Test domains (images)} & \textbf{All} & \textbf{Known} & \textbf{Coverage} \\
\midrule
\csname @@input\endcsname tables/\mainsession_cross_domain_summary_rows.tex 
\bottomrule
\end{tabularx}}{\fbox{\parbox{0.9\linewidth}{\centering [Table not available for session \mainsession]}}}
}
\end{table}

\begin{figure}[H]
\begin{center}
\includegraphics[width=\linewidth]{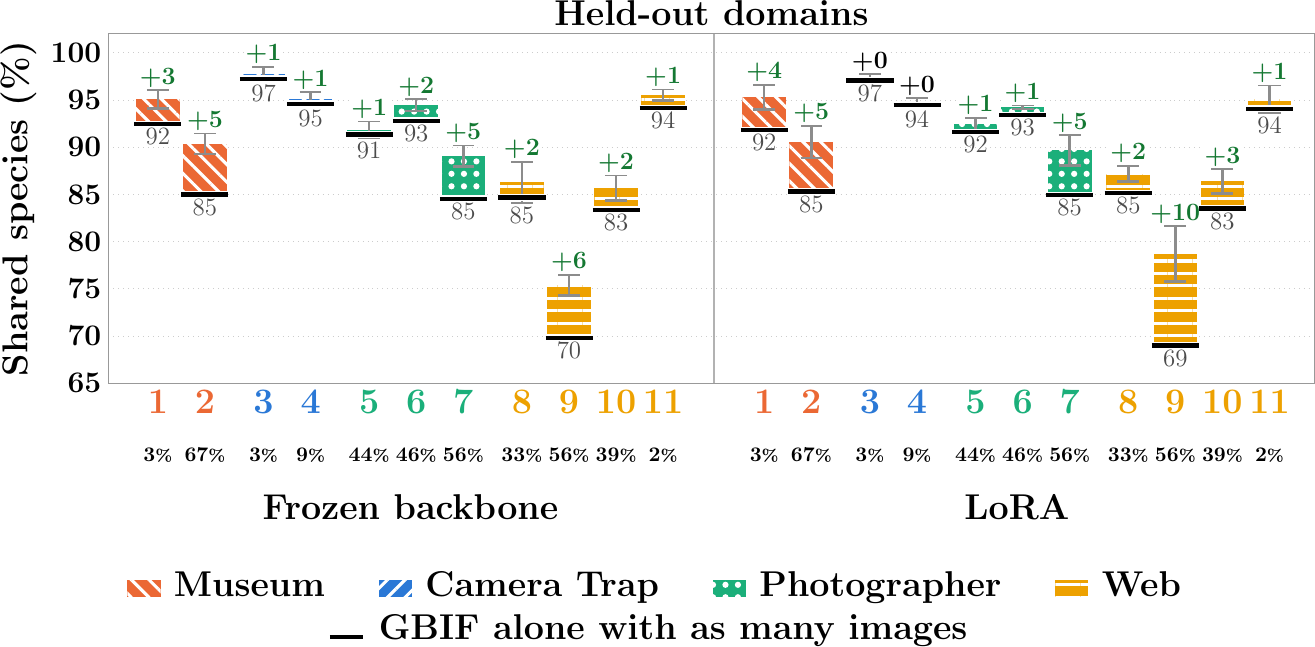}
\end{center}
\caption{Shared-species accuracy of each dataset + GBIF model vs.\ size-matched GBIF control on pooled held-out curated domains (the three domains outside the dataset's own). Bars start at control performance (solid lines) and show point differences. Percentages under the dataset numbers give the share of test images from shared species. Numbers refer to datasets in Figure~\ref{fig:data-category_chart}.}
\label{fig:dataset_heldout_gain_chart}
\end{figure}

\begin{figure}[H]
\begin{center}
\includegraphics[width=\linewidth]{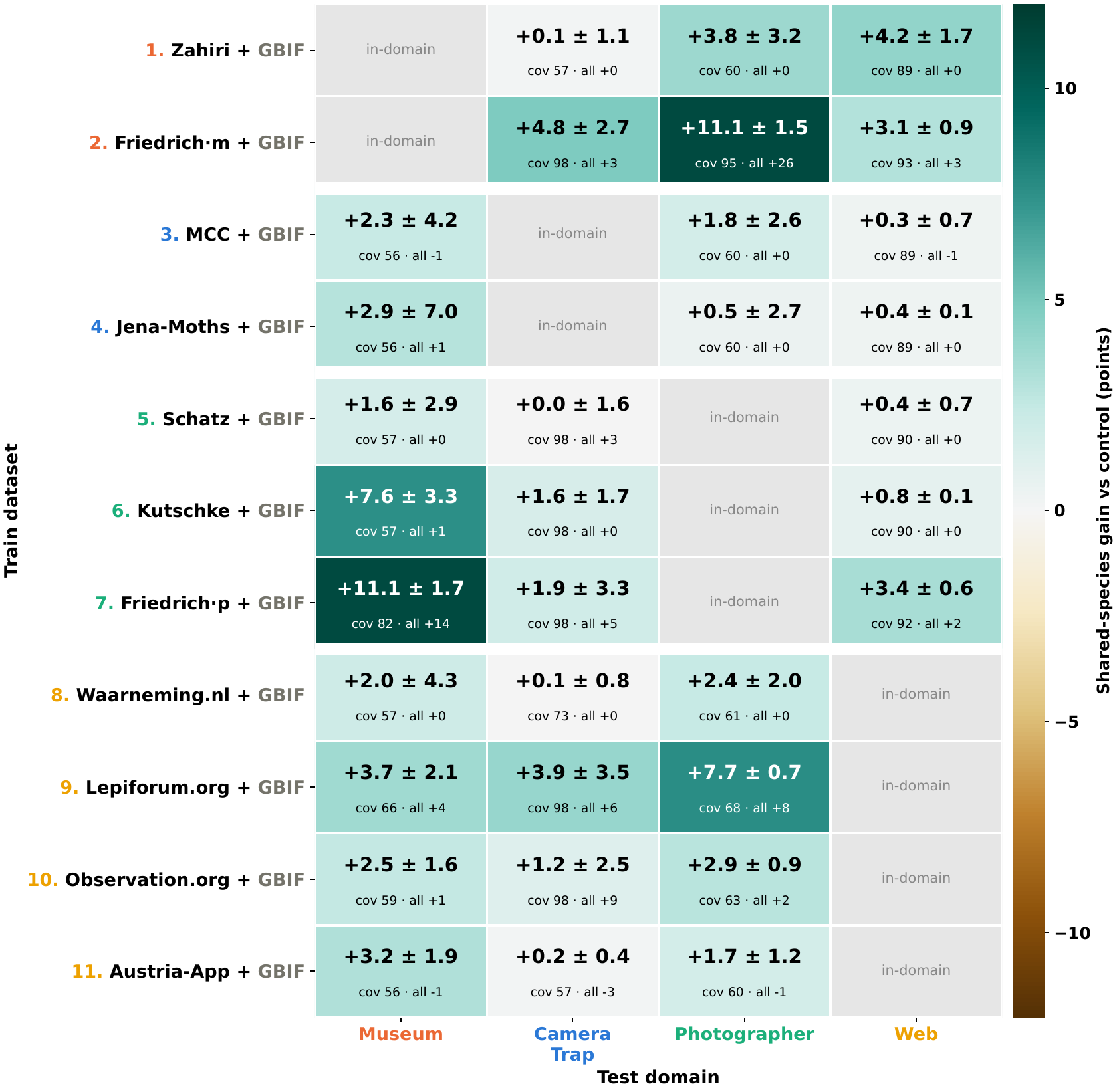}
\end{center}
\caption{Shared-species gain in points (mean $\pm$ std over 5 folds) of each frozen-backbone dataset + GBIF model over its size-matched GBIF control, per held-out test domain, as in Figure~\ref{fig:cross_domain_matrix}. Small numbers give Coverage (cov, \%) and the difference in accuracy on all test images to the control (all, points). Grey cells are the dataset's own domain. Numbers refer to datasets in Figure~\ref{fig:data-category_chart}.}
\label{fig:dataset_cross_domain_matrix}
\end{figure}

\paragraph{Dataset Level}
Figure~\ref{fig:dataset_heldout_gain_chart} shows the pooled shared-species gains, Table~\ref{tab:dataset_cross_domain_summary} accuracy on all test images, known species, and Coverage, and Figure~\ref{fig:dataset_cross_domain_matrix} the gains per test domain, as Figure~\ref{fig:cross_domain_matrix} does for domains. On held out domains, the Museum dataset \ds{2} at +5.4, the Web dataset \ds{9} at +5.6, and the Photographer dataset \ds{7} at +4.6 add most on unseen domains and also raise Coverage most (+14.3 to +18.9 points), while the remaining eight datasets stay between +0.5 and +2.7 points.

\begin{table}[H]
\centering
\caption{Held-out domain accuracy of frozen backbone single dataset models on all test images (All), known species (Known), and Coverage (\%).}
\label{tab:dataset_cross_domain_summary}
{\footnotesize
\setlength{\tabcolsep}{2pt}
\begin{tabularx}{\linewidth}{l l l r r X}
\toprule
\textbf{Domain} & \textbf{Training data} & \textbf{Test domains (images)} & \textbf{All} & \textbf{Known} & \textbf{Coverage} \\
\midrule
\csname @@input\endcsname tables/\mainsession_ablations_cross_domain_summary_rows.tex 
\bottomrule
\end{tabularx}
}
\end{table}

\subsection{EU-Moths}
\label{app:eu_results}

\begin{figure}[H]
\begin{center}
\includegraphics[width=\linewidth]{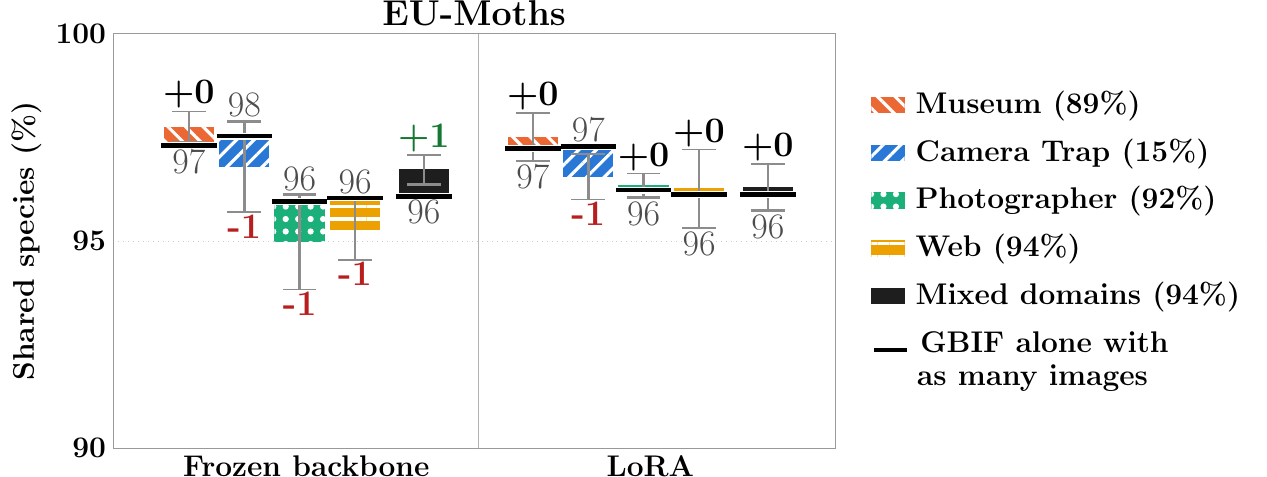}
\end{center}
\caption{Shared-species accuracy of each domain + GBIF model vs.\ size-matched GBIF control on EU-Moths. Bars start at control performance (solid lines) and show point differences. Legend percentages give the share of test images from shared species.}
\label{fig:eu_gain_chart}
\end{figure}

\paragraph{Domain Level}
Figure~\ref{fig:eu_gain_chart} shows the shared-species comparison on EU-Moths of Section~\ref{sec:results_eu}.

\begin{figure}[H]
\begin{center}
\includegraphics[width=\linewidth]{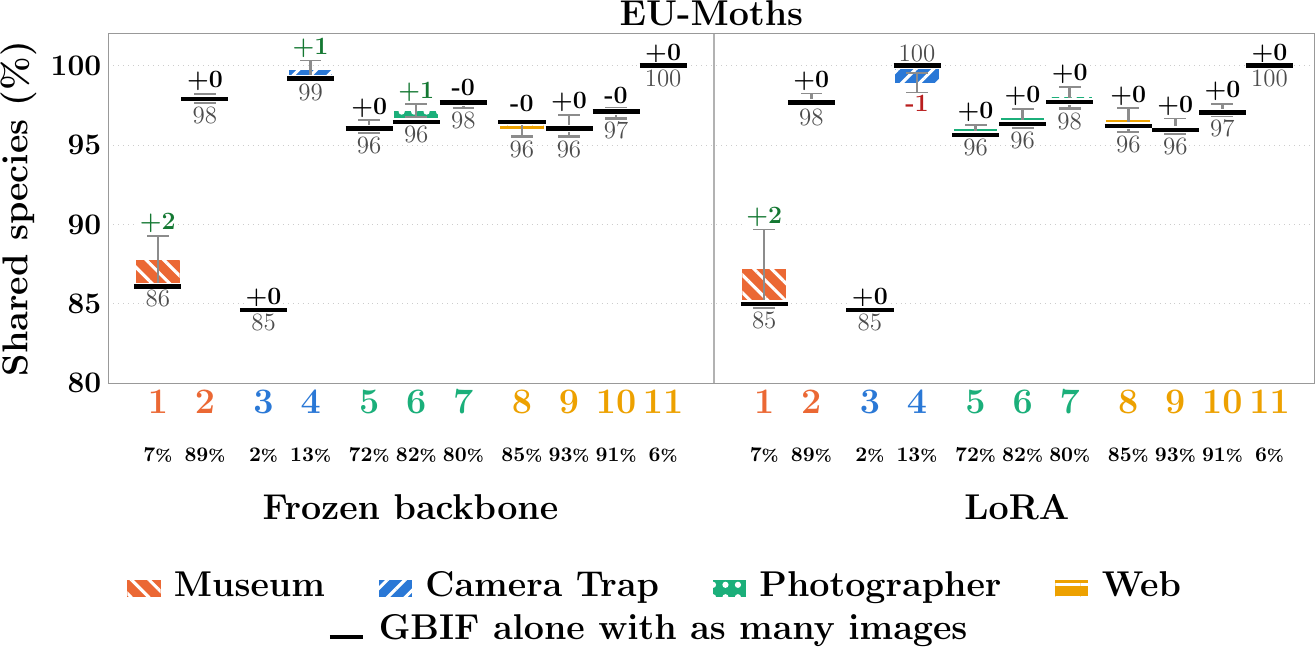}
\end{center}
\caption{Shared-species accuracy of each dataset + GBIF model vs.\ size-matched GBIF control on EU-Moths. Bars start at control performance (solid lines) and show point differences. Percentages under the dataset numbers give the share of test images from shared species. Numbers refer to datasets in Figure~\ref{fig:data-category_chart}.}
\label{fig:dataset_eu_gain_chart}
\end{figure}

\paragraph{Dataset Level}
Figure~\ref{fig:dataset_eu_gain_chart} shows the comparison on EU-Moths. Single dataset ablations on EU-Moths stay within 1 point of size-matched controls except the Museum dataset \ds{1} at +2.

\end{document}

%% file: tables/dom25_head_composition_rows.tex
\textcolor[HTML]{eb6834}{\textbf{Museum}} & Zahiri + Friedrich·m + GBIF & 4093 & 91.2\,$\pm$\,0.5 & 90.6\,$\pm$\,0.5 & 90.6\,$\pm$\,0.5 & 90.6\,$\pm$\,0.2 \\
\midrule
\textcolor[HTML]{2a78d6}{\textbf{Camera Trap}} & MCC + Jena-Moths + GBIF & 2860 & 90.4\,$\pm$\,1.0 & 89.6\,$\pm$\,0.5 & 90.6\,$\pm$\,0.5 & 90.0\,$\pm$\,0.2 \\
\midrule
\textcolor[HTML]{1baf7a}{\textbf{Photographer}} & Schatz + Kutschke + Friedrich·p + GBIF & 3647 & 90.9\,$\pm$\,1.1 & 91.6\,$\pm$\,0.5 & 90.5\,$\pm$\,0.3 & 90.7\,$\pm$\,0.4 \\
\midrule
\textcolor[HTML]{eda100}{\textbf{Web}} & Waarneming.nl + Lepiforum.org + Observation.org + Austria-App + GBIF & 4096 & 90.9\,$\pm$\,0.5 & 91.7\,$\pm$\,1.0 & 90.5\,$\pm$\,0.3 & 90.5\,$\pm$\,0.4 \\
\midrule
\textcolor[HTML]{1e1e1e}{\textbf{Mixed domains}} & Museum + Camera Trap + Photographer + Web + GBIF & 4826 & 92.6\,$\pm$\,0.7 & 91.9\,$\pm$\,0.8 & 90.5\,$\pm$\,0.4 & 90.5\,$\pm$\,0.1 \\

%% file: tables/dom25_ablations_head_composition_rows.tex
\textcolor[HTML]{eb6834}{\textbf{Museum}} & Zahiri + GBIF & 2854 & 90.7\,$\pm$\,0.4 & 89.6\,$\pm$\,0.4 & 90.4\,$\pm$\,0.4 & 90.1\,$\pm$\,0.2 \\
\textcolor[HTML]{eb6834}{\textbf{Museum}} & Friedrich·m + GBIF & 4092 & 90.9\,$\pm$\,0.4 & 90.9\,$\pm$\,0.3 & 90.8\,$\pm$\,0.4 & 90.6\,$\pm$\,0.3 \\
\midrule
\textcolor[HTML]{2a78d6}{\textbf{Camera Trap}} & MCC + GBIF & 2853 & 90.0\,$\pm$\,0.9 & 89.5\,$\pm$\,0.5 & 90.5\,$\pm$\,0.5 & 89.7\,$\pm$\,1.1 \\
\textcolor[HTML]{2a78d6}{\textbf{Camera Trap}} & Jena-Moths + GBIF & 2860 & 90.9\,$\pm$\,0.5 & 90.2\,$\pm$\,0.4 & 90.1\,$\pm$\,0.4 & 89.7\,$\pm$\,0.8 \\
\midrule
\textcolor[HTML]{1baf7a}{\textbf{Photographer}} & Schatz + GBIF & 2908 & 90.8\,$\pm$\,0.4 & 90.3\,$\pm$\,0.4 & 90.7\,$\pm$\,0.4 & 89.9\,$\pm$\,0.6 \\
\textcolor[HTML]{1baf7a}{\textbf{Photographer}} & Kutschke + GBIF & 2891 & 90.8\,$\pm$\,0.4 & 90.4\,$\pm$\,0.6 & 90.2\,$\pm$\,0.6 & 89.7\,$\pm$\,0.4 \\
\textcolor[HTML]{1baf7a}{\textbf{Photographer}} & Friedrich·p + GBIF & 3588 & 89.9\,$\pm$\,0.4 & 90.6\,$\pm$\,0.6 & 90.5\,$\pm$\,0.7 & 90.5\,$\pm$\,0.5 \\
\midrule
\textcolor[HTML]{eda100}{\textbf{Web}} & Waarneming.nl + GBIF & 2909 & 90.4\,$\pm$\,0.7 & 90.5\,$\pm$\,0.7 & 90.3\,$\pm$\,0.7 & 89.8\,$\pm$\,0.5 \\
\textcolor[HTML]{eda100}{\textbf{Web}} & Lepiforum.org + GBIF & 4032 & 90.9\,$\pm$\,0.8 & 90.8\,$\pm$\,0.6 & 90.5\,$\pm$\,0.1 & 90.4\,$\pm$\,0.4 \\
\textcolor[HTML]{eda100}{\textbf{Web}} & Observation.org + GBIF & 2961 & 91.1\,$\pm$\,0.8 & 91.2\,$\pm$\,0.4 & 90.4\,$\pm$\,0.3 & 90.1\,$\pm$\,0.4 \\
\textcolor[HTML]{eda100}{\textbf{Web}} & Austria-App + GBIF & 2853 & 89.9\,$\pm$\,0.4 & 90.2\,$\pm$\,0.5 & 90.8\,$\pm$\,0.4 & 90.4\,$\pm$\,0.4 \\